\documentclass[letterpaper]{article} %
\usepackage[preprint]{aaai2027}                 %
\usepackage[hyphens]{url}             %
\usepackage{graphicx}                 %
\usepackage{natbib}                   %
\usepackage{caption}                  %
\usepackage{amsmath}
\usepackage{amssymb}   %
\usepackage{booktabs}
\graphicspath{{figures/}}
\newcommand{\an}{\textsc{AnchorNorm}}
\newcommand{\bpb}{\textsc{bpb}}

\title{Price, Don't Erase:\\ An Amplitude Budget That Generalizes Per-Token Normalization}
\author{
    Meiying Xue\textsuperscript{\rm 1},
    Bing Zhou\textsuperscript{\rm 2}\corresponding
}
\affiliations{
    \textsuperscript{\rm 1}Institute of Synthetic Biology, Shenzhen Institutes of Advanced Technology,
    Chinese Academy of Sciences, Shenzhen, China\\
    \textsuperscript{\rm 2}Cellopus AI, Beijing, China\\
    my.xue@siat.ac.cn, bzhou@cellopus.com
}

\begin{document}
\maketitle

\begin{abstract}
Standard transformers normalize each token independently at the block input, discarding amplitude information by projecting tokens onto a fixed-radius hypersphere. We demonstrate that this de facto
industry standard is a degenerate, silently expensive corner of a broader design space. Erasing amplitude at the read leaves it unpriced by the training loss, so the optimizer parks an
unbounded activation outlier at a structural fixed point of causal attention. Our survey of public
checkpoints up to 32B parameters finds these outliers in every model that leaves the residual write
unnormalized, while every model that constrains it stays below that range. They are precisely what causes naive low-bit
quantization to collapse. Crucially, we show the pathology is separable from attention's functional
requirements: quantization failure is driven by the outlier's extreme amplitude, not by the attention
its position receives. To address this, we price amplitude rather than discarding it. We introduce a
one-parameter amplitude budget that generalizes per-token normalization, recovering standard
normalization as its zero-amplitude limit; its interior is a parameter-free, strictly causal
normalizer that suppresses outlier formation. Consequently, models trained with our budget survive
naive per-tensor INT8 quantization on real integer kernels, up to 0.78B parameters, where standard
baselines collapse, while holding the residual
stream at several times the baseline's effective rank. Our approach keeps the attention the sink
receives, adds no parameters and negligible compute, and modestly improves pre-training loss.
\end{abstract}

\begin{links}
    \link{Code}{https://github.com/cellopus/anchor-norm}
\end{links}

\section{Introduction}
Virtually every pre-norm Transformer relies on a seemingly unquestioned design choice at each block input: 
per-token normalization, typically implemented via LayerNorm \citep{ba2016layernorm} or its modern successor 
RMSNorm \citep{zhang2019rmsnorm}. This mechanism projects each token onto a fixed-radius hypersphere, 
preserving its directional orientation while discarding its amplitude. However, this choice comes with a
hidden cost. Trained Transformers consistently develop a strange organ. A small subset of tokens, such as
\texttt{BOS} or specific delimiters,
\begin{figure}[!t]\centering
\includegraphics[width=\linewidth]{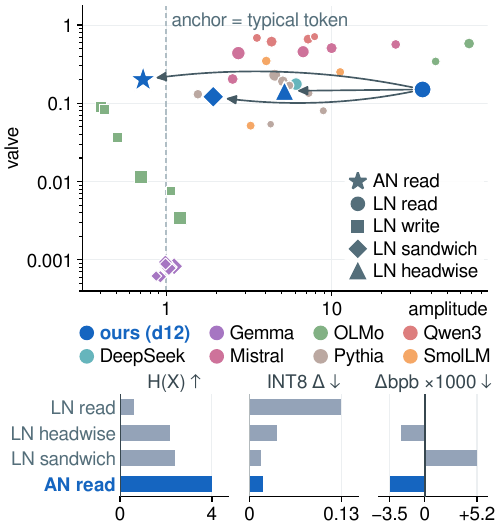}
\caption{Architectural interventions decouple the attention sink's amplitude from its
valve---but not for free. \emph{Top:} amplitude ($\mathrm{rms}(x_0)$ over median content
$\mathrm{rms}(x_t)$) against valve (attention mass on position~0), both over the last three
layers; at the dashed line the anchor equals a typical token. Shape is norm placement (LN $=$
LayerNorm family, RMSNorm included), size a public model's parameter count; blue is ours
(ReLU$^2$, d12, 3 seeds), arrows the shift from RMSNorm. Only \an{} (AN read) crosses
($0.73$, 3/3 seeds), holding more
position-0 mass than any of the eight public checkpoints that also cross ($0.20$ vs $0.09$,
OLMo-2 13B). Both write norms stop short ($1.9$, $5.2$) with $1.4$--$1.9\times$ less mass.
\emph{Bottom:} what each buys and is charged, in the measures of Table~\ref{tab:panel}:
representation $H(X)$, naive INT8 damage and $\Delta$\bpb{} vs RMSNorm.}\label{fig:teaser}
\end{figure}%
carry residual norms orders of magnitude larger than those of
normal content tokens. These are the \emph{massive activations} identified by \citet{sun2024massive},
co-located with the \emph{attention sinks} of \citet{xiao2023streamingllm}. Current literature largely
treats the phenomenon as an immutable fixture of the architecture. Streaming inference pipelines
explicitly retain these sink tokens, and an entire ecosystem of outlier-aware quantization frameworks
\citep{dettmers2022llmint8,xiao2023smoothquant,lin2024awq} exists largely because these outliers
cause naive per-tensor low-bit quantization to collapse.

This architectural state of affairs did not emerge by accident. A decade of empirical refinement has 
systematically reshaped the Transformer: moving normalization before each sublayer to enable deep stacks 
to train without warmups \citep{xiong2020prenorm}; replacing LayerNorm with the more efficient RMSNorm 
\citep{zhang2019rmsnorm}; introducing query-key normalization to prevent attention logits from exploding 
\citep{henry2020qknorm,dehghani2023vit22b}; reintroducing normalization at the sublayer \emph{output} 
via sandwich \citep{ding2021cogview} or reordered \citep{olmo2025olmo2} variants; and evolving the 
feed-forward network from ReLU through GELU to gated SwiGLU \citep{shazeer2020glu} and squared ReLU 
\citep{so2021primer}. These modifications succeeded, and most were designed to tame the destabilizing
activations and logits of large models. They also share a trajectory. Each strips token amplitude out
of computations where it would otherwise shape the representation.
Yet the attention sink outlives all of them; even models with query-key
normalization still show first-token amplitude ratios of $186\text{--}513\times$.

This raises a further puzzle, since the attention sink may not be an artifact one should seek to eliminate.
\citet{queipo2026sinks} demonstrate that attention sinks and the mid-network \emph{compression valley}, the
region where the representation collapses toward a single direction, are two perspectives of the same underlying
phenomenon, intrinsically bound by the anchor's share of the residual norm. The sink is therefore not merely a
defect, but deeply entangled with how a network compresses and structures information.

This apparent tension resolves once we conceptualize this strange organ as consisting of two distinct components. 
The first component is \emph{amplitude}, characterized by a token whose residual norm dwarfs all others, which arises as 
an artifact of the read-side normalization and acts as the primary culprit behind quantization collapse. The second component
is the \emph{valve}: the attention that position~0, the structural fixed point of causal attention, receives from
heads with nothing relevant to attend to, which the softmax uses as a no-op reservoir. We measure it by attention mass and query--key
alignment; the value-side direction is beyond our measurements. The pathology resides in the former and the function in
the latter, and the two move independently. Removing the amplitude while keeping the valve modestly improves loss
(Figure~\ref{fig:teaser}). Because prior architectural lineages do not separate the two, they suppress the symptom at a
cost elsewhere, in loss or in the representation.

Complete amplitude erasure is not the only option: standard normalization is one boundary of a broader
design space. Our survey of 157 public checkpoints across eleven model families finds this amplitude
pathology in every model that leaves the residual write unnormalized, at ratios of $15\text{--}513\times$,
and below that range in every model that constrains it (median $1.3\times$, maximum $10.9\times$). We show these
outliers are \emph{grown, not born}, developing across every training trajectory. Two mechanistic joints
explain them. Erasing amplitude at the read leaves it unpriced by the training loss,
while an unnormalized write lets the optimizer spend that freedom at causal attention's position-zero fixed point.
The remedy is a \emph{generalization} in which complete erasure is the $A{=}0$ boundary of a
one-parameter \emph{amplitude budget}, whose interior \an{} instantiates. Because the cost is enforced
at the \emph{read} against a position that attends only to itself, the reference stays a
constant that no attention mask can perturb.

\paragraph{Contributions.}
Our key findings and technical contributions are structured as follows:
\begin{itemize}\itemsep2pt
  \item \textbf{Decomposition of the Attention Sink (\S2).} We demonstrate that the attention sink's amplitude, the pathology, and its valve, the function, are decoupled in practice, rather than merely in theory. 
  We systematically measure both dimensions across public checkpoints and controlled matched pairs.
  \item \textbf{Population-Scale Empirical Characterization (\S2).} Through a comprehensive survey of 
  157 public checkpoints across eleven model families, where normalization placement is empirically 
  measured rather than assumed, we show that the sink tracks the unnormalized residual \emph{write}, 
  develops progressively during training, and constitutes the exact outlier that per-tensor post-training 
  quantization (PTQ) frameworks are designed to mitigate.
  \item \textbf{A Generalized Amplitude Framework (\S3).} We introduce a one-parameter budget that unifies 
  standard per-token normalization ($A{=}0$, RMSNorm) and an unbounded read ($A{=}\infty$). 
  Our proposed method, \an{}, instantiates its interior with $A{=}1$ as a default that needs no tuning, offering a parameter-free,
  strictly causal formulation that requires caching only a single scalar per block.
  \item \textbf{Mechanistic Cost Accounting (\S4).} By evaluating four architectural variants, we reveal
  that both write-side fixes remove the outlier and both leave the representation only half-recovered,
  while one keeps the loss and the other posts the worst loss of any variant.
  Enforcing the budget at the read phase is the only design that lands on both frontiers at once.
  \item \textbf{Empirical and Downstream Payoffs (\S4).} Models trained under our budget survive naive 
  per-tensor INT8 PTQ that otherwise collapses the baseline, on real int8 kernels and in downstream accuracy. Furthermore, they keep the sink's valve,
  maintain a residual trunk with several times the effective rank of the baseline, and achieve modest
  loss improvements at negligible computational cost.
\end{itemize}

\noindent The observed loss improvement of $0.2$--$0.5\%$ is evidence that the budgeted stream is
fundamentally better structured, rather than the primary justification for its adoption.

\section{The Sink in the Wild}\label{sec:problem}
If massive activations were an idiosyncrasy of particular pipelines, datasets, or scales, they would
be a curiosity. We probe 157 public checkpoints, 35 finals across ten lineages plus fourteen
training ladders, with one frozen forward-only probe. Every model sees identical raw text through
its own tokenizer, with no \texttt{BOS} insertion, so position~0 carries arbitrary
content. The finals span Pythia \citep{biderman2023pythia}, OLMo-1/2/3
\citep{groeneveld2024olmo,olmo2025olmo2,olmo2025olmo3}, Qwen3 \citep{yang2025qwen3}, Gemma-2/3
\citep{gemma2024gemma2,gemma2025gemma3}, Mistral-7B/Ministral-3/Mistral-Small
\citep{jiang2023mistral,liu2026ministral3,mistral2025small3}, SmolLM-1/2/3
\citep{benallal2024smollm,benallal2025smollm2,bakouch2025smollm3}, and DeepSeek-V2-Lite
\citep{deepseek2024v2}; the ladders add TinyLlama \citep{zhang2024tinyllama}. We record two statistics per checkpoint, and the separation between
them is this paper's subject: \textbf{amplitude}, the peak over block inputs of mean first-token
residual RMS over median content RMS, and \textbf{valve}, the peak attention mass on position~0.
Every architectural axis is read off each checkpoint's own parameter names and config rather than
assumed from a family label.

\begin{figure}[t]\centering
\includegraphics[width=\linewidth]{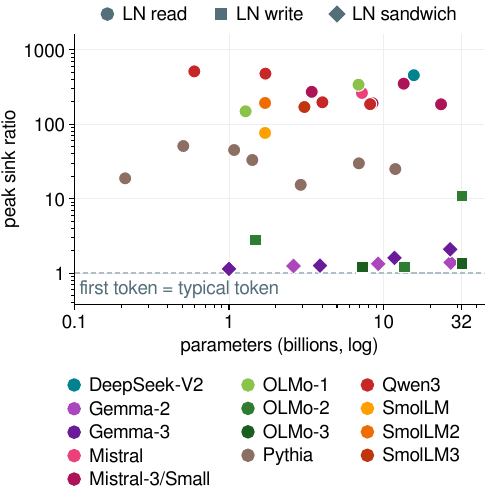}
\caption{The sink follows the residual write. Peak first-token sink ratio (residual
$\mathrm{rms}(x_0)$ over median content $\mathrm{rms}(x_t)$, maximized over block inputs) across 35
public finals; public checkpoints only, our matched pairs are in
Figure~\ref{fig:teaser}. Shape is norm placement, as there. \emph{LN
read} is a norm on the sublayer input, \emph{LN write} one on its output before the residual
add, \emph{LN sandwich} both; ``LN'' is the LayerNorm family, RMSNorm included. Colour is
lineage, one shade per generation. Nothing reaches the dashed line, where the first token is
no larger than a typical one.}\label{fig:wild}
\end{figure}

\paragraph{Three factors, not two cohorts.} Norm placement is two independent binary choices, a norm
on the sublayer \emph{input} (read) and one on its \emph{output} before the residual add
(write); learnable QK normalization is a third. Crossing them separates what a cohort label
bundles (Table~\ref{tab:factors}).

\begin{table}[t]\centering\small\setlength{\tabcolsep}{5pt}
\begin{tabular}{cccrrr}
\toprule
read & write & QK & $n$ & amplitude & valve \\
\midrule
1 & 1 & 1 & 4  & $1.4\times$   & 0.003 \\
1 & 1 & 0 & 3  & $1.3\times$   & 0.002 \\
1 & 0 & 1 & 4  & $338\times$   & 0.747 \\
1 & 0 & 0 & 18 & $160\times$   & 0.307 \\
0 & 1 & 1 & 6  & $1.3\times$   & 0.035 \\
\bottomrule
\end{tabular}
\caption{The 35 public finals crossed by norm placement: a norm on the sublayer input (read), one on
its output before the residual add (write), and learnable QK normalization (1 = present). Each cell
gives its count $n$ and the medians of peak amplitude and valve; three of the eight combinations
have no public model.}\label{tab:factors}
\end{table}

Every cell with a write norm sits at $1.3$--$1.4\times$; every cell without one sits at
$160$--$338\times$. The gap falls along the \emph{write}, not the read. Gemma-2/3 (rows 1--2) erase amplitude at the block input exactly as Pythia does and still have no sink. Marginally, a write norm
gives median $1.3\times$ ($n{=}13$) against $186\times$ without one ($n{=}22$). This identification
was unavailable until Gemma, because no earlier public family occupied the read$\,{=}\,$write
$\,{=}\,1$ cell, and the two were perfectly confounded.

\paragraph{Cost-free supply, structural demand.} A pre-norm Transformer reads $\mathrm{norm}(x)$ at
every sublayer, so the readable state is whatever survives the norm. A parameter-free RMSNorm maps each
token exactly onto the radius-$\sqrt{C}$ sphere (a learned gain would make it an ellipsoid), so
direction survives and amplitude is erased. The loss therefore puts no direct price on residual
amplitude. Only the read is invariant: scaling $x_t$ by $\lambda$ leaves the sublayer output $f_t$
unchanged, but the residual keeps the scale, so the next state $\lambda x_t + f_t$ differs.
Amplitude's one effect is to shrink every later update relative to the token, as
$|f_t|/|\lambda x_t|\propto 1/\lambda$, which we argue freezes its direction against later writes,
the property a sink needs. That is the incentive. Whether the coordinate
is actually spent is settled at the write, where a norm on the sublayer output caps what each block
can add. The two are separable causally, not just observationally. Holding the read fixed at RMSNorm
and adding only a write norm removes the sink in our own models ($21.9\times\!\to\!2.1\times$ at d8, 3/3 seeds). Demand is the other half. Attention weights must sum to one, so a head with nothing
relevant to attend to must dump its surplus somewhere---the functional valve
\citep{xiao2023streamingllm}. Where it parks is structural: in a causal LM position~0 attends only to
itself at every layer, so its representation is input-independent, weight-determined, and visible to
every query. It is the ideal warehouse for a free coordinate, since it never interferes with content.

\paragraph{Two organs, already visible in the public record.} Amplitude and valve are not one
phenomenon under two names. OLMo-2/3 hold amplitude at $1.3\times$ while keeping a structural valve
an order of magnitude above Gemma's ($0.035$ vs $0.002$); the families with no write norm run both
high ($160$--$338\times$ and $0.31$--$0.75$); and Gemma declines the structural host entirely while
its demand is plainly still met, its top ten token types absorbing ${\sim}36\%$ of all attention
mass. The sharpest case is the write-norm cohort's one exception, OLMo-2 32B at $10.9\times$---not a
faint copy of the sink but its inverse. Its peak is \emph{mid-network} ($55\%$ up the stack, against
a median of $19\%$ for the $22$ write-free models) and it carries the lowest position-0 mass of
any model outside Gemma, $0.005$: the amplitude is there and nothing reads it. The shape recurs at OLMo-2 1B
($2.79\times$ at $56\%$), so within one family under one fixed normalization the two organs
anti-correlate across all four sizes ($1.21/0.126$, $1.25/0.096$, $2.79/0.009$, $10.9/0.005$). The
populations stay disjoint even so ($10.9\times$ against a write-free minimum of $15.4\times$), and the law
survives the exception it explains. One can suppress the amplitude and
keep the valve, suppress both, or keep both. So ``sink'' conflates an \emph{amplitude artifact} (free
supply, unbounded RMS, the per-tensor-quantization killer) with a \emph{functional valve} that is
learned and useful. The account is falsifiable in a specific way: a fix that prices amplitude should
suppress the $100\times$-class sink, leave the valve mass intact, and thereby repair per-tensor
quantization at no functional cost. \S\ref{sec:method} builds that fix and \S\ref{sec:exp} tests all
three.

\begin{figure*}[t]\centering
\includegraphics[width=\linewidth]{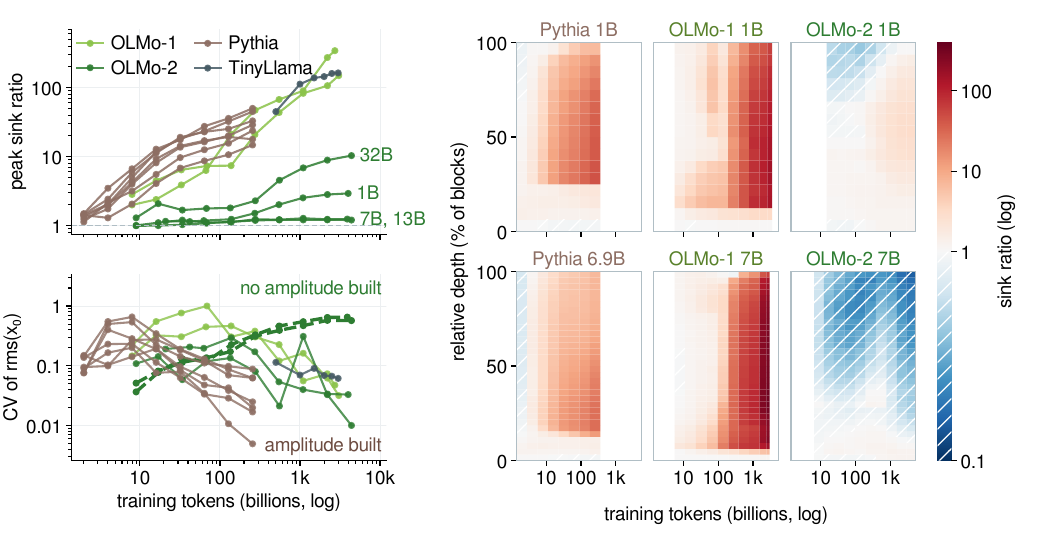}
\caption{Grown, not born---and a band, not a layer. \emph{Upper left:} peak sink ratio over training
tokens across fourteen intermediate-checkpoint ladders, coloured by lineage as in
Figure~\ref{fig:wild}; labels give OLMo-2's sizes. \emph{Lower left:} the cross-sample CV of the first token's RMS on
the same axis. It falls in all twelve ladders that build amplitude and \emph{rises} in the two
(dashed) that do not. \emph{Right:} the same quantity resolved by layer, over six of
those ladders ($55$ revisions), depth-matched within each class (16 blocks at 1B, 32 at 7B), with
colour diverging about the same $1\times$ reference (hatched below it). OLMo-2 opens no band at either
scale out to $4$T tokens, and at 7B the first token is \emph{smaller} than a typical one from $9\%$
depth to the output.}\label{fig:ladders}
\end{figure*}

\paragraph{Grown, not born, and laid down as a band.} The ladders (2B\,$\to$\,4.4T tokens) show the
sink is a product of training, not initialization. Every ladder opens near $1\times$, and those
without a write norm climb monotonically with none plateauing (Pythia-410M $1.5\!\to\!51\times$,
OLMo-1-7B $2\!\to\!340\times$; Figure~\ref{fig:ladders}, left). Over-training buys more
sink, never less. Resolved by layer, the climb has two phases that separate cleanly in time.
\emph{First the band opens.} At the earliest revision not one model, write-free or not, has a single
block above $3\times$, a level no write-norm final reaches save OLMo-2 32B. Within $16$B
tokens for Pythia and $275$B for OLMo-1, $6$--$10\%$ of each run, the write-free ladders are already
past it across $75$--$97\%$ of their blocks: $90\%$ of all the width they will ever have.
\emph{Then it deepens in place.} The width barely moves again while the peak climbs another order of
magnitude, reaching $90\%$ of its final value only at the \emph{last} revision in all four cases,
its location drifting from $3$--$12\%$ of depth to $19$--$31\%$.
Meanwhile the cross-sample CV of the first token's RMS \emph{collapses} wherever amplitude is built:
the twelve ladders finishing above $2.5\times$ land at $0.005$--$0.09$, the two that stay at
$1.2\times$ climb to $0.57$--$0.65$ (Figure~\ref{fig:ladders}, lower left). The
split is amplitude, not the write norm, since OLMo-2 1B and 32B carry one and collapse anyway. The
optimizer is building the warehouse in real time, and we can watch it become weight-determined. OLMo-2 opens no band
at all---zero blocks above $3\times$ at every revision, at both scales, out to $4$T tokens. The write
norm does not slow the construction down; it prevents it from starting.

\paragraph{Three nulls: the mask, not the mixer or RoPE.} Qwen3 normalizes Q and K and sinks
\emph{hardest} ($338\times$). QK norm bounds the \emph{score} path, but amplitude reaches the loss
through the value path and the residual, which it never touches. DeepSeek-V2-Lite replaces the mixer
wholesale (latent attention, compressed KV, MoE) and still sinks at $456\times$. One further control
needs no cross-family assumption, because it varies \emph{within} one set of weights: in SmolLM3
the nine layers that drop RoPE match the twenty-seven that keep it (valve $0.531$ vs $0.518$;
amplitude $82.8\times$ vs $81.5\times$). Position~0's privilege comes from the causal mask, not from
the mixer or the positional encoding.

\paragraph{What it costs.} A per-tensor quantization scale must cover the largest activation entering
a linear layer, and the error it induces is relative to the typical one, so the quantity that
matters is the \emph{ratio}, not the magnitude. Peak $|$activation$|$ against the same layer's median
content RMS has median $8{,}834$ without a write norm and $114$ with one, a $77\times$ separation
(ranges $613$--$49{,}966$ and $72$--$5{,}278$; the tails overlap). Absolute magnitudes do not
separate the cohorts at all. Gemma runs a deliberately large residual stream and posts the survey's
biggest raw activations while carrying no sink, and that is itself the point: what breaks per-tensor
quantization is dynamic range, not scale. This is the outlier the outlier-aware PTQ stack exists to
survive. Practice treats the sink as weather. We argue it is plumbing, and \S\ref{sec:exp} shows the
deployed plumbing fix is not free.

\section{The Amplitude Budget}\label{sec:method}
Erasing amplitude is one setting of a knob, not a property of normalization. We make the knob
explicit without giving up what per-token normalization buys, per-step scale stability, and without
adding parameters, breaking causality, or breaking the KV cache. With
$\mathrm{rms}(x)=\big(\tfrac{1}{C}\sum_i x_i^2\big)^{1/2}$ and $\mathrm{rmsnorm}(x)=x/\mathrm{rms}(x)$,
read the stream through a companded gain on each token's amplitude relative to a content-stable
reference RMS $c$:
\begin{equation}
\begin{split}
g_t &= \frac{\mathrm{rms}(x_t)}{c}, \qquad
\hat g_t = \exp\!\big(A\,\tanh(\log g_t / A)\big), \\[2pt]
x_t &\leftarrow \mathrm{rmsnorm}(x_t)\cdot \hat g_t .
\end{split}
\end{equation}
The \emph{amplitude budget} $A$, in nats, spans the design space. At $A{=}0$ the gain collapses to
$\hat g_t\equiv1$ and the read is exactly RMSNorm (the amplitude-erasing core every per-token
normalizer shares, LayerNorm differing only by mean-centering), so all amplitude is discarded. At
$A{=}\infty$ the gain is the raw ratio $g_t$, the read becomes $x_t/c$, and amplitude is entirely
free; we call this corner \emph{unbounded}. The canonical $A{=}1$ ($g\in[e^{-1},e]$, one nat of head-room) sits between and \emph{prices}
amplitude: the log-gain is bounded, not erased.
\textbf{Per-token normalization is the $A{=}0$ corner of this family}; \an{} is its interior,
at $A{=}1$ unless another budget is named. In a
causal LM the reference $c$ is the first (\texttt{BOS}) token's RMS, so the method needs the same
token at position~0 in every sequence (\S\ref{sec:limits}).

\begin{figure}[t]\centering
\includegraphics[width=\linewidth]{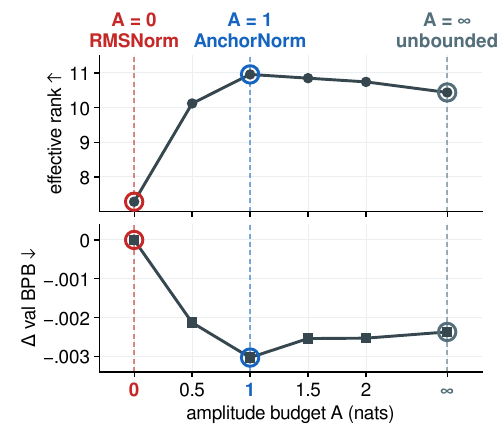}
\caption{One knob, two measures (d8, 3 seeds): the \emph{mechanism} (top: trunk effective rank, by
participation ratio) and the \emph{payoff} (bottom: $\Delta$ val \bpb{} vs RMSNorm). $A$ bounds the per-token
gain to $g\in[e^{-A},e^{A}]$: $A{=}0$ \emph{is} RMSNorm (red), $A{=}1$ is \an{} (blue) and
$A{=}\infty$ is unbounded (grey). RMSNorm collapses trunk rank onto the sink; any
positive budget restores it and prices the sink out, and both measures optimize at $A{=}1$. d8 shows
the mildest collapse, which deepens with scale (RMSNorm's trunk rank $2.6$ at d12 and $1.7$ at 0.48B,
versus $8.3$ and $4.2$ under \an{}).}\label{fig:family}
\end{figure}

\paragraph{Where it acts, and why that is not the deployed fix.} \S\ref{sec:problem} separated two
jobs: the read decides whether amplitude is \emph{visible to the loss}, the write decides whether it
\emph{accretes}. A write norm takes the second, capping what each block may add and leaving the
incentive untouched. \an{} takes the first, and does so in a self-regulating way. The divisor
\emph{is} the reference token's own amplitude, so inflating the sink lowers every other token's read
gain, $\partial\log\hat g_t/\partial\log c=-\mathrm{sech}^2(\log g_t/A)$, where RMSNorm gives
exactly zero. Growing the sink is no longer free. It is not clamped; the reason to build one is
priced. That distinction is invisible on the sink
statistic, where both routes succeed, and \S\ref{sec:exp} is where it becomes visible.

\paragraph{The reference must be a structural fixed point, not merely a stable one.} Causal
position~0 attends only to itself, so its representation is input-independent by construction. One
might expect any low-variance statistic to serve. It does not. Against RMSNorm at d8 (3 seeds), only
the \texttt{BOS} fixed point wins ($-0.0028$ \bpb{}, 3/3). Every input-dependent reference
\emph{loses}, whether a content-token anchor ($+0.0021$), a full-sequence context-mean ($+0.0022$,
losing \emph{despite} an unfair non-causal future-peek), or a causal running-mean ($+0.0018$). A
pooled mean has genuinely low variance, but pooling dilutes the self-regulation above by ${\sim}T$,
and the dilution flips the sign. The requirement is a \emph{self-regulating} fixed point, which causal
attention supplies structurally and bidirectional architectures do not, which is why we scope the
method to causal language models rather than discovering the scope empirically.

\paragraph{The reference is a model constant.} Because $\hat g_0 = 1$, \an{} reduces to RMSNorm at the
anchor, and position~0 attends only to itself; so $x_0$'s trajectory through the stack depends on the
anchor embedding and the weights alone. Then $\mathrm{rms}(x_0)$ at each block input is not runtime
state but a constant of the trained model, $L$ scalars fixable at export. Position~0 reads
no other token, so no attention mask can reach them, and sliding windows, chunked prefill, and
cache eviction leave the reference exactly where it was. What StreamingLLM must retain is position~0's
\emph{KV}, so that tokens can attend to it; what \an{} needs is $L$ floats. The cost is $O(L)$, not
$O(\mathrm{context})$.

\section{Experiments}\label{sec:exp}
\paragraph{Setup.} The model, optimizer and training recipe are adapted from nanochat
\citep{karpathy2025nanochat}. All models train on ClimbMix \citep{diao2025climb} at the natural
Chinchilla horizon for their depth, with paired seeds (42/123/456) and val \bpb{} as the metric; the
size ladder is scored on one shared 10.5M-token validation set. Both norms are parameter-free, so no
comparison is confounded by capacity. Each contrast shares one recipe, and a baseline older than
its treatment was checked against a rerun, since baselines from different versions of one codebase
can differ by more than the effects under test.

\paragraph{Pricing suppresses the sink.} On the survey statistic of \S\ref{sec:problem}, matched pairs
move from $64.7\times$ to $5.0\times$ at d12 and from $160.6\times$ to $11.9\times$ at 0.48B; the
\texttt{BOS} residual RMS falls from ${\sim}1900$ to ${\sim}30$. That is the causal core of an
otherwise observational survey, measured with the same probe. The baseline sits in the write-free
band of Figure~\ref{fig:wild}, and the treatment leaves it without carrying a write norm.
The trunk that carries them is better conditioned, with effective rank $2.6\!\to\!8.3$ at d12 and
$1.7\!\to\!4.2$ at 0.48B.

\paragraph{What the deployed fixes cost.} \S\ref{sec:problem} showed that a norm on the residual write
also removes the sink, and \S\ref{sec:method} predicted that it does so by capping the symptom rather
than removing the incentive. Four variants under one recipe (ReLU$^2$, d12, 3 seeds) test that directly. We
score each on loss, on the sink (the anchor's share $s$ of the residual norm), on the
representation (the mid-network matrix entropy $H(X)$ of the block-input stream and its spectral
concentration $p_1$, following \citet{queipo2026sinks}), and on naive INT8 (dynamic per-tensor
W8A8, \bpb{} increase); Table~\ref{tab:panel} gives all four.

\begin{table}[t]\centering\small\setlength{\tabcolsep}{2.5pt}
\begin{tabular}{lrcrrrr}
\toprule
& $\Delta$\bpb{} & seeds & $s$ & $p_1$ & $H(X)$ & INT8 $\Delta$ \\
\midrule
RMSNorm            & ---                 & ---  & 0.655 & 0.885 & 0.63 & $+$0.132 \\
head-wise          & $-$0.0024           & 3/3  & 0.045 & 0.706 & 2.15 & $+$0.040 \\
sandwich           & $+$0.0052           & 0/3  & 0.003 & 0.670 & 2.40 & $+$0.016 \\
\an{}              & $\mathbf{-0.0035}$  & 3/3  & 0.009 & \textbf{0.380} & \textbf{4.00} & $+$0.019 \\
\bottomrule
\end{tabular}
\caption{What the deployed fixes cost (ReLU$^2$, d12, 3 seeds): RMSNorm, the two write norms
(head-wise and sandwich) and \an{}. \emph{seeds}: the seeds in which the variant beats RMSNorm; the
anchor's share $s$ of the residual norm, $p_1$ and $H(X)$ as defined in the text; INT8 $\Delta$: \bpb{} increase under naive dynamic
per-tensor W8A8.}\label{tab:panel}
\end{table}

\noindent Three readings, every cell a 3-seed mean. \textbf{Removing the sink is not sufficient to
recover the representation.} Both write-side variants, head-wise \citep{li2026structural} and
sandwich, cut the anchor's share $s$ by $15$--$200\times$ and take most of the quantization
dividend (sandwich as much as ours), then stall together at $p_1\!\approx\!0.69$ where pricing reaches $0.380$, with entropy
recovering $3.4\times$ and $3.8\times$ against $6.4\times$. \textbf{That residual collapse is not a
leftover sink.} At those $s$ the bound of \citet{queipo2026sinks} leaves $3.6$ and $4.1$ nats of
slack, so what concentrates the stream is the content tokens, not the anchor---a different failure,
not a smaller one. \textbf{And the two write norms differ on loss, not
representation.} Head-wise keeps a margin where sandwich posts the worst loss of any variant, yet they
land within $0.04$ of each other on $p_1$. Pricing at the read is the only variant on both frontiers, and
the only one with no parameters. The gap widens with depth. Recovery reaches $15\times$ at 0.48B,
where the baseline runs at $0.11$ nats with $p_1{=}0.98$---effectively rank one.

\paragraph{It is coupling, not a temperature.} The obvious reduction (that a per-token gain is just
a learned scale, so a free scalar would do) is false on every signature at d8 (3 seeds). Giving each layer a free
learnable multiplier on its pre-norm input reproduces none of \an{}'s behaviour: the margin vanishes
($-0.00002$ \bpb{}), the sink \emph{returns} (anchor RMS $309$, above the baseline's $263$), and
per-tensor PTQ gets \emph{worse} than the baseline ($+0.086$, outlier $1848$). Nor is the divisor
merely a normalizing constant. Stop-gradient on it (keeping the exact same per-forward value but
cutting the feedback) destabilizes training outright, with 2 of 3 seeds failing to converge. The
gradient path through the divisor is the mechanism \S\ref{sec:method} requires, and a static scale
cannot supply it.

\begin{figure}[t]\centering
\includegraphics[width=\linewidth]{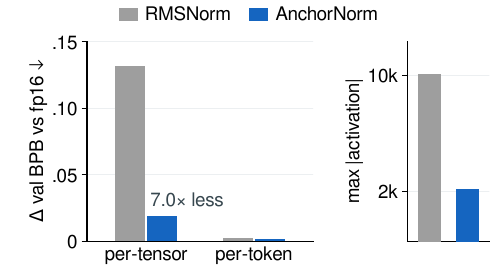}
\caption{Naive INT8 PTQ degradation (the d12 RMSNorm and \an{} models of Table~\ref{tab:panel}, 3 seeds, dynamic per-tensor scales): \an{} survives
per-tensor where the baseline collapses; the activation $|$max$|$ at right sets the per-tensor scale. Per-token
quantization closes the gap, confirming the outlier as the mechanism.}\label{fig:quant}
\end{figure}

\paragraph{The receipt: naive per-tensor INT8.} If the decomposition is right, removing the amplitude
should repair per-tensor quantization without costing the function. It does (Figure~\ref{fig:quant}).
Under naive, outlier-unaware W8A8 with a dynamic per-tensor activation scale (each call's absmax),
the d12 baseline of Table~\ref{tab:panel} degrades by $+0.132$ \bpb{} and \an{} by $+0.019$, $7.0\times$
less, 3/3 seeds. The gap \emph{widens} with scale, to $+0.461$ vs $+0.063$ ($7.3\times$, 3/3 seeds)
at 0.48B. Per-token quantization, which pays for finer scales, erases the difference between models
($+0.0254$ vs $+0.0246$ at 0.48B): the token-wise outlier is the mechanism.
Pricing makes per-tensor usable, not equal to per-token.
The result holds on deployed kernels (Table~\ref{tab:int8}). Real int8 GEMMs match the simulation
within $0.0024$ \bpb{} in every cell, and with a static, calibrated per-tensor scale, the cheapest
deployed scheme, RMSNorm's damage is $4.6\times$ \an{}'s at 0.48B, $12\times$ at 0.78B and
$3.2$--$3.7\times$ at d12 on two further corpora, 3/3 seeds each. Downstream accuracy agrees: static
INT8 halves RMSNorm's CORE, the 22-task in-context suite of \citet{li2024dclm}, and costs \an{}
$0.004$, 3/3 seeds. The effect composes with the outlier-aware stack rather than competing with it.
SmoothQuant and AWQ improve both models, and rotation \citep{ashkboos2024quarot,liu2025spinquant}
spreads channel outliers but keeps each token's norm, so a per-tensor scale still spans the sink: with
rotations folded in, static per-tensor damage is $+0.252$ vs $+0.016$ ($15\times$), and unrotated
\an{} beats rotated RMSNorm in every seed.

\begin{table}[t]\centering\small
\setlength{\tabcolsep}{3.5pt}
\begin{tabular}{lrr}
\toprule
static per-tensor W8A8 & RMSNorm & \an{} \\
\midrule
0.48B, \bpb{} damage       & $+0.363$ & $+0.079$ \\
\quad with rotation        & $+0.252$ & $+0.016$ \\
\quad CORE, fp16${\to}$INT8 & $0.194{\to}0.098$ & $0.195{\to}0.190$ \\
0.78B, \bpb{} damage       & $+1.19$  & $+0.10$ \\
d12 DCLM, damage           & $+0.211$ & $+0.057$ \\
d12 FineWeb-Edu, damage    & $+0.176$ & $+0.056$ \\
\bottomrule
\end{tabular}
\caption{Deployed INT8: a static, calibrated per-tensor activation scale with per-channel weights,
three seeds, \an{} better in every seed of every row. Damage is the \bpb{} increase over the model's
own fp16. The 0.48B and 0.78B rows run real int8 GEMMs with int32 accumulation; the corpus rows are
simulated, which matches the kernels within $0.0024$. Rotations are three random orthogonal matrices
folded in exactly. \an{} is $A{=}1$, except at 0.78B, where $A{=}1$ and $A{=}2$ give $+0.095$ and
$+0.098$.}\label{tab:int8}
\end{table}

\paragraph{The valve survives.} The amplitude is suppressed and the valve is not. Averaged over
layers, RMSNorm and \an{} place the same ${\sim}9\%$ of attention mass on
position~0 (d12, 3 seeds) while the \texttt{BOS} amplitude differs $60\times$; over the last three
layers \an{} places more (Figure~\ref{fig:teaser}). The query's alignment with the position-0 key is
also unchanged ($\cos(q,k_0)$ $0.062$ vs $0.063$). This is the dissociation \S\ref{sec:problem} found across public families, reproduced
under a controlled intervention. Training dynamics add a temporal version we did not design for. The
valve appears ${\sim}170$ steps \emph{before} the amplitude that later occupies it, in every seed of
both models, so demand is structural and the exploitation of free supply is learned, in that order.

\begin{table}[t]\centering\small
\setlength{\tabcolsep}{4pt}
\begin{tabular}{lrrr}
\toprule
& \multicolumn{2}{c}{recipe LR} & $2\times$ LR \\
\cmidrule(lr){2-3}\cmidrule(lr){4-4}
model & $A{=}1$ & $A{=}2$ & better $A$ \\
\midrule
d8               & $-0.0030$        & ---       & $-0.0029$ \\
d12              & $-0.0034^{a}$    & ---       & $-0.0037$ \\
d16              & $-0.0041^{b}$    & ---       & $-0.0025$ \\
0.48B (d20)      & $-0.0027$        & $-0.0040$ & $-0.0031$ \\
0.78B (d24)      & $-0.0015$        & $-0.0030$ & $-0.0035$ \\
\midrule
d12, DCLM        & ---              & ---       & $-0.0037$ \\
d12, FineWeb-Edu & ---              & ---       & $-0.0035$ \\
\bottomrule
\end{tabular}
\caption{The margin ladder: val \bpb{} of \an{} minus RMSNorm, three seeds, negative in every seed of
every cell, scored on one shared 10.5M-token validation set (the corpus rows on their own). Each
size has its own recipe (batch $0.26$M to $1$M tokens per step); $2\times$ doubles its LR and runs
\an{} at the budget that is better at the recipe LR ($A{=}1$ to d16, $A{=}2$ above). ---: not part
of this comparison. $^a$On a second set of GPUs, $-0.0026$. $^b$Against an RMSNorm rerun at the
treatment's code version; the original baseline gives $-0.0033$.}\label{tab:ladder}
\end{table}

\paragraph{A small margin, at every size and two learning rates.} Table~\ref{tab:ladder} puts every
size on one shared validation set. Against RMSNorm, \an{} improves val \bpb{} in every cell, 3/3
seeds each, by $0.2$--$0.5\%$ from d8 to 0.78B. At $A{=}1$ the margin is smallest at 0.78B
($-0.0015$), so we claim no constant margin with scale; there $A{=}2$ holds $-0.0030$. Each size
re-derives batch size and LR within one recipe. At twice that LR the sign holds at every size, and from 0.48B up RMSNorm gains nothing from the higher LR, so the margins are not an
artifact of an under-tuned baseline; tuning each norm's LR separately at d12 widens the margin to
$-0.0039$. Nor is it ClimbMix's: at d12 it is the same on DCLM \citep{li2024dclm} and FineWeb-Edu
\citep{penedo2024fineweb}, each trained and scored on its own data. \an{} also beats unbounded at
every depth through 0.48B, where unbounded diverges in 2 of 3 seeds. $A{=}1$ is a default that needs no
tuning, not a universal optimum: it is the interior optimum of the d8 sweep
(Figure~\ref{fig:family}; both measures turn at the corner, and the interior is a flat basin) and
beats $A{=}2$ at d12 and d16, but $A{=}2$ wins at 0.48B and 0.78B (by $0.0013$ and $0.0015$, 3/3
each), so the best budget grows mildly with scale. We do not present $0.2$--$0.5\%$ as the reason
to adopt the method, but as evidence that a priced stream is a better stream, alongside a
representation that stays open and a model that quantizes. The margin also depends on the
activation and the learning rate. At d12 and the recipe's LR it holds under ReLU$^2$ ($-0.0035$) and
SwiGLU ($-0.0022$), 3/3 seeds each, but not under GELU ($+0.00003$, 1/3). At twice that LR it holds
under ReLU, GELU, SwiGLU and GeGLU ($-0.0028$ to $-0.0056$, 3/3 each); under GELU the gain comes from
\an{} using the higher LR, which RMSNorm does not. We report this boundary and claim no mechanism
for it. The other two axes do not track the loss margin, and SwiGLU is the ablation that shows it. \an{} reaches
the same entropy endpoint there as under ReLU$^2$ ($4.00$, from a $1.9\times$ different baseline) and
the same INT8 damage ($+0.023$ vs $+0.019$), 3/3 seeds on both.

\paragraph{Robustness and boundaries.} The bound is what makes \an{} the default rather than
unbounded, and it pays on both sides of deployment: in training, the bound holds zero skipped steps
to $4\times$ the base learning rate where unbounded overflows at $1.5\times$; at inference,
perturbing the anchor leaves \an{} finite everywhere and ${\sim}2.3\times$ less sensitive, where
unbounded reaches NaN past a quarter nat. Streaming costs the $L$ cached scalars of
\S\ref{sec:method} and nothing else. With the anchor supplied as the constant it is, evicting
position~0's KV entirely costs $+0.96$ PPL against the baseline's own $+0.72$, the same order;
re-deriving it from a sliding window costs $+34$. Finally, the scope: QK normalization stays
RMS in every model, because anchoring the score path \emph{hurts} ($+0.0043$) while anchoring the value
path helps ($-0.0014$), a sign flip within one sublayer that we report as a boundary rather than
explain.

\section{Related Work}\label{sec:related}
\paragraph{Massive activations and attention sinks.} \citet{sun2024massive} document residual entries
of enormous magnitude concentrated on a few tokens; \citet{xiao2023streamingllm} show position~0
functions as an \emph{attention sink} whose retention is necessary for streaming;
\citet{darcet2024registers} find the vision analogue. \citet{gu2025sinkemerge} trace the sink's
emergence to softmax normalization and find that norm placement does not change it, which matches
our split: the valve forms first, and the read norm decides only whether amplitude follows.
\citet{fesser2026unifying}, concurrently, separate two mechanisms behind similar sink patterns, a
no-op and a broadcast; our split is instead between the amplitude the residual carries and the
attention the position receives. This literature establishes the phenomenon and
treats the sink as a fixture to be \emph{kept}. We give it a cause, a remedy, and the population-level
reading it has taken case by case. Across ten lineages the sink tracks one measured architectural
factor, and the ladders show it emerging as the free-amplitude account predicts.

\paragraph{Sinks and representation.} \citet{queipo2026sinks} connect attention sinks to the
mid-network \emph{compression valley}, showing that the anchor's share of the residual norm lower-bounds
the spectral concentration and so upper-bounds the representation's entropy. We adopt their metrics and
find the coupling parts in both directions. Their bound makes sink removal \emph{permit} a flatter
valley, not produce one. Head-wise write normalization relaxes it ${\sim}15\times$ and the model takes
only part of what that permits, recovering $3.4\times$ of entropy where pricing reaches $6.4\times$
(\S\ref{sec:exp}). Nor does a valley
need a sink. OLMo-2 32B, the amplitude-without-a-sink exception of \S\ref{sec:problem}, puts its
valley at $98\%$ depth and its amplitude peak at $55\%$; at that peak the anchor holds $5\%$ of the
residual norm and leaves $1.7$ nats of slack under a bound that never binds, while its 13B sibling,
whose amplitude never exceeds $1.2\times$, has a valley all the same. Our own baseline's real sink holds $70\%$ and
pulls bound and entropy down together on one layer. The bound is never violated, only idle, so the
sink is neither necessary nor sufficient for the valley, and which intervention removes it decides
whether the freed capacity is used.

\paragraph{Outlier-aware quantization.} The activation outlier is the central obstacle to low-bit
inference. LLM.int8() \citep{dettmers2022llmint8} isolates outlier channels in fp16; SmoothQuant
\citep{xiao2023smoothquant} migrates activation scale into the weights; AWQ \citep{lin2024awq} protects
salient weight channels. All three \emph{engineer around} an outlier that already exists, as do rotations
\citep{ashkboos2024quarot,liu2025spinquant}, which spread channel outliers but keep each token's
norm, and prefixes \citep{son2024cushioncache,chen2024prefixquant}, which move token-wise outliers
into a cached prefix. Others prevent it in training: \citet{bondarenko2023quantizable} and gated
attention \citep{qiu2025gated} edit \emph{attention} so heads can no-op without a sink, and OSP
\citep{park2025osp} pre-trains against channel-wise outliers. \an{} acts on the incentive the
read-side norm creates, so the driving outlier is suppressed and naive per-tensor quantization
becomes viable. We do not evaluate these preventive methods; they act on other parts of the model
and should compose with ours.

\paragraph{Normalization design.} LayerNorm \citep{ba2016layernorm} and RMSNorm
\citep{zhang2019rmsnorm} erase token amplitude by construction. DyT \citep{zhu2025dyt} and
normalization-free residual schemes ask whether the norm is needed at all and answer by
\emph{removing} it; BHyT \citep{byun2026bhyt} replaces it with a bounded tanh map for stability.
We answer more conservatively, by generalizing: per-token normalization is the $A{=}0$ endpoint of a
one-parameter family whose interior, in our tests, improves on it, so erasure is recovered
exactly rather than competed with. The closest \emph{deployed} alternative is not a read-side variant
at all but the write-side placement of Gemma-2/3 and OLMo-2/3, whose own reports motivate it by
training stability; on our reading the sink suppression it achieves is an unremarked consequence,
and \S\ref{sec:exp} measures what that route costs in representation and in loss. Peri-LN
\citep{kim2025periln} normalizes sublayer outputs as our sandwich variant does, and
\citet{kan2025stability} show in theory that a norm on the sublayer output bounds the hidden-state
growth Pre-LN permits; both agree with our first table.

\section{Limitations}\label{sec:limits}
The validation margin is modest ($0.2$--$0.5\%$ \bpb{}; at $A{=}1$, smallest at 0.78B), and we do not
present it as the primary contribution. Full-precision downstream accuracy is level: at 0.78B,
\an{}'s CORE lead comes from one task (BoolQ). The margin also depends on the activation and the
learning rate (under GELU it needs twice the recipe's LR, \S\ref{sec:exp}), and the method is scoped
to causal language models by construction, since the reference is causal attention's position-0
fixed point and every input-dependent substitute we tested loses. We can draw the activation
boundary but not explain it. The quantization dividend is broader (at twice the LR it holds under
every activation we tested except plain ReLU), which is why we lead with it. Write-side norms obtain
much of it too, so the case for the read rests on the joint profile of loss, representation and
quantization, not on INT8 alone.

\an{} requires a fixed first token. Packed training rows must start with \texttt{BOS}, and prompts
without one must prepend it, as Llama and Gemma do; training on rows cut at arbitrary points costs
$73\%$ of the loss margin and reverses the INT8 gain. Its compute is negligible but not zero:
$+2.6$--$3.6\%$ on compiled bf16 prefill at 0.48B and $+2.0$--$2.5\%$ training time at 0.78B, a share
that falls with width. Scale invariance
holds only for the normalized read, not for the residual network (\S\ref{sec:problem}). Our evidence
that the valve survives is attention mass and query--key alignment; the value-side direction of the
sink is not measured.

Our causal evidence tops out at 0.78B, and corpora beyond ClimbMix are tested at d12 only. The
survey is observational, because
public families differ in data, tokenizer, and optimizer; it establishes the diagnosis at
population level while the claim for \an{} rests on the matched pairs, and one within-model control
(NoPE) is the only fully identified factor in it. Mistral and TinyLlama carry the
sink on delimiters rather than position~0, so the fixed-point account is the common causal-LM case,
not the only one. The reading of the normalization lineage in \S1 is ours, offered retrospectively:
we claim a convergence in what these choices act on, not anyone's stated intent.

Two negative results belong here. At 0.48B the priced stream is still
concentrated ($p_1{=}0.78$), and what remains is \emph{directional} rather than amplitude. We remove
one half of the sink and deliberately leave the other, so this is scope, not a partial fix, but a
reader wanting an uncollapsed representation should know the amplitude route does not deliver one.
Our main quantization numbers are simulated; real int8 kernels reproduce them (\S\ref{sec:exp}),
but at our 0.48B width int8 GEMMs do not beat bf16 (they do at 7B and 70B shapes), so we claim
accuracy, not speed. The streaming figures come from re-laid contiguous windows rather than a live
decode loop.

\section{Conclusion}
Massive activations are not weather. They are the predictable product of a design choice, and the
public record already contains the counterfactual. Where a norm sits on the residual write, the sink
does not form. But ``attention sink'' names two things: an amplitude artifact that breaks
quantization, and a valve the model uses. Every remedy that cannot tell them apart
pays for the confusion somewhere. Normalizing inside attention and normalizing every sublayer output
both remove the outlier and both stop half-way on the representation; the second also costs loss.
Pricing amplitude at the read, against a reference the attention mask cannot move, does both. Naive
per-tensor quantization works, the
representation stays open, and the loss improves modestly, at no parameters and negligible compute, with RMSNorm
recovered exactly as the $A{=}0$ endpoint. The training ladders say the same thing from the other
side: an anchor turns weight-determined only where a model has amplitude to park there, so what
pricing removes is the reason to build the warehouse rather than the warehouse itself. Erasing
amplitude was never mandatory. It is one corner of
a family the field never left, and the interior is the better default.

\bibliography{anchornorm_aaai27}

\begin{thebibliography}{48}
\providecommand{\natexlab}[1]{#1}

\bibitem[{Ashkboos et~al.(2024)Ashkboos, Mohtashami, Croci, Li, Cameron, Jaggi
  et~al.}]{ashkboos2024quarot}
Ashkboos, S.; Mohtashami, A.; Croci, M.~L.; Li, B.; Cameron, P.; Jaggi, M.;
  et~al. 2024.
\newblock {QuaRot}: Outlier-Free 4-Bit Inference in Rotated {LLMs}.
\newblock In \emph{Advances in Neural Information Processing Systems
  (NeurIPS)}, volume~37, 100213--100240.

\bibitem[{Ba, Kiros, and Hinton(2016)}]{ba2016layernorm}
Ba, J.~L.; Kiros, J.~R.; and Hinton, G.~E. 2016.
\newblock Layer Normalization.
\newblock arXiv:1607.06450.

\bibitem[{Bakouch et~al.(2025)Bakouch, Ben~Allal, Lozhkov, Tazi, Tunstall
  et~al.}]{bakouch2025smollm3}
Bakouch, E.; Ben~Allal, L.; Lozhkov, A.; Tazi, N.; Tunstall, L.; et~al. 2025.
\newblock {SmolLM3}: Smol, Multilingual, Long-Context Reasoner.
\newblock Hugging Face blog, \url{https://huggingface.co/blog/smollm3}.
\newblock Accessed: 2026-12-03.

\bibitem[{Ben~Allal et~al.(2025)Ben~Allal, Lozhkov, Bakouch,
  Mart{\'\i}n~Bl{\'a}zquez, Penedo, Tunstall et~al.}]{benallal2025smollm2}
Ben~Allal, L.; Lozhkov, A.; Bakouch, E.; Mart{\'\i}n~Bl{\'a}zquez, G.; Penedo,
  G.; Tunstall, L.; et~al. 2025.
\newblock {SmolLM2}: When Smol Goes Big---Data-Centric Training of a Small
  Language Model.
\newblock arXiv:2502.02737.

\bibitem[{Ben~Allal et~al.(2024)Ben~Allal, Lozhkov, Bakouch, von Werra, and
  Wolf}]{benallal2024smollm}
Ben~Allal, L.; Lozhkov, A.; Bakouch, E.; von Werra, L.; and Wolf, T. 2024.
\newblock {SmolLM}: Blazingly Fast and Remarkably Powerful.
\newblock Hugging Face blog, \url{https://huggingface.co/blog/smollm}.
\newblock Accessed: 2026-12-03.

\bibitem[{Biderman et~al.(2023)Biderman, Schoelkopf, Anthony, Bradley, O'Brien,
  Hallahan et~al.}]{biderman2023pythia}
Biderman, S.; Schoelkopf, H.; Anthony, Q.; Bradley, H.; O'Brien, K.; Hallahan,
  E.; et~al. 2023.
\newblock Pythia: A Suite for Analyzing Large Language Models Across Training
  and Scaling.
\newblock In \emph{International Conference on Machine Learning (ICML)}.

\bibitem[{Bondarenko, Nagel, and Blankevoort(2023)}]{bondarenko2023quantizable}
Bondarenko, Y.; Nagel, M.; and Blankevoort, T. 2023.
\newblock Quantizable Transformers: Removing Outliers by Helping Attention
  Heads Do Nothing.
\newblock In \emph{Advances in Neural Information Processing Systems
  (NeurIPS)}.

\bibitem[{Byun et~al.(2026)Byun, Choi, Kim, Park, and Song}]{byun2026bhyt}
Byun, H.; Choi, Y.; Kim, T.; Park, S.; and Song, K. 2026.
\newblock Bounded Hyperbolic Tangent: A Stable and Efficient Alternative to
  Pre-Layer Normalization in Large Language Models.
\newblock In \emph{International Conference on Machine Learning (ICML)}.

\bibitem[{Chen et~al.(2024)Chen, Liu, Wang, Bin, Shao, and
  Luo}]{chen2024prefixquant}
Chen, M.; Liu, Y.; Wang, J.; Bin, Y.; Shao, W.; and Luo, P. 2024.
\newblock {PrefixQuant}: Eliminating Outliers by Prefixed Tokens for Large
  Language Models Quantization.
\newblock arXiv:2410.05265.

\bibitem[{Darcet et~al.(2024)Darcet, Oquab, Mairal, and
  Bojanowski}]{darcet2024registers}
Darcet, T.; Oquab, M.; Mairal, J.; and Bojanowski, P. 2024.
\newblock Vision Transformers Need Registers.
\newblock In \emph{International Conference on Learning Representations
  (ICLR)}.

\bibitem[{{DeepSeek-AI}(2024)}]{deepseek2024v2}
{DeepSeek-AI}. 2024.
\newblock {DeepSeek-V2}: A Strong, Economical, and Efficient Mixture-of-Experts
  Language Model.
\newblock arXiv:2405.04434.

\bibitem[{Dehghani et~al.(2023)Dehghani, Djolonga, Mustafa, Padlewski, Heek,
  Gilmer et~al.}]{dehghani2023vit22b}
Dehghani, M.; Djolonga, J.; Mustafa, B.; Padlewski, P.; Heek, J.; Gilmer, J.;
  et~al. 2023.
\newblock Scaling Vision Transformers to 22 Billion Parameters.
\newblock In \emph{International Conference on Machine Learning (ICML)}.

\bibitem[{Dettmers et~al.(2022)Dettmers, Lewis, Belkada, and
  Zettlemoyer}]{dettmers2022llmint8}
Dettmers, T.; Lewis, M.; Belkada, Y.; and Zettlemoyer, L. 2022.
\newblock {LLM.int8()}: 8-bit Matrix Multiplication for Transformers at Scale.
\newblock In \emph{Advances in Neural Information Processing Systems
  (NeurIPS)}.

\bibitem[{Diao et~al.(2025)Diao, Yang, Fu, Dong, Su, Kliegl
  et~al.}]{diao2025climb}
Diao, S.; Yang, Y.; Fu, Y.; Dong, X.; Su, D.; Kliegl, M.; et~al. 2025.
\newblock {Nemotron-CLIMB}: Clustering-based Iterative Data Mixture
  Bootstrapping for Language Model Pre-training.
\newblock In \emph{Advances in Neural Information Processing Systems
  (NeurIPS)}.

\bibitem[{Ding et~al.(2021)Ding, Yang, Hong et~al.}]{ding2021cogview}
Ding, M.; Yang, Z.; Hong, W.; et~al. 2021.
\newblock {CogView}: Mastering Text-to-Image Generation via Transformers.
\newblock In \emph{Advances in Neural Information Processing Systems
  (NeurIPS)}.

\bibitem[{Fesser et~al.(2026)Fesser, Jacobs, Fel, Keller, and
  Kakade}]{fesser2026unifying}
Fesser, L.; Jacobs, M.; Fel, T.; Keller, A.; and Kakade, S. 2026.
\newblock A Unifying View of Attention Sinks: From Mechanisms to Architectural
  Interventions.
\newblock arXiv:2606.08105.

\bibitem[{{Gemma Team}(2024)}]{gemma2024gemma2}
{Gemma Team}. 2024.
\newblock Gemma 2: Improving Open Language Models at a Practical Size.
\newblock arXiv:2408.00118.

\bibitem[{{Gemma Team}(2025)}]{gemma2025gemma3}
{Gemma Team}. 2025.
\newblock Gemma 3 Technical Report.
\newblock arXiv:2503.19786.

\bibitem[{Groeneveld et~al.(2024)Groeneveld, Beltagy, Walsh, Bhagia, Kinney,
  Tafjord et~al.}]{groeneveld2024olmo}
Groeneveld, D.; Beltagy, I.; Walsh, P.; Bhagia, A.; Kinney, R.; Tafjord, O.;
  et~al. 2024.
\newblock {OLMo}: Accelerating the Science of Language Models.
\newblock In \emph{Annual Meeting of the Association for Computational
  Linguistics (ACL)}.

\bibitem[{Gu et~al.(2025)Gu, Pang, Du, Liu, Zhang, Du, Wang, and
  Lin}]{gu2025sinkemerge}
Gu, X.; Pang, T.; Du, C.; Liu, Q.; Zhang, F.; Du, C.; Wang, Y.; and Lin, M.
  2025.
\newblock When Attention Sink Emerges in Language Models: An Empirical View.
\newblock In \emph{International Conference on Learning Representations
  (ICLR)}.

\bibitem[{Henry et~al.(2020)Henry, Dachapally, Pawar, and
  Chen}]{henry2020qknorm}
Henry, A.; Dachapally, P.~R.; Pawar, S.; and Chen, Y. 2020.
\newblock Query-Key Normalization for Transformers.
\newblock In \emph{Findings of the Association for Computational Linguistics:
  EMNLP}.

\bibitem[{Jiang et~al.(2023)Jiang, Sablayrolles, Mensch, Bamford, Chaplot
  et~al.}]{jiang2023mistral}
Jiang, A.~Q.; Sablayrolles, A.; Mensch, A.; Bamford, C.; Chaplot, D.~S.; et~al.
  2023.
\newblock Mistral {7B}.
\newblock arXiv:2310.06825.

\bibitem[{Kan et~al.(2025)Kan, Li, Zhang, Sahai, Osher, Kumar, and
  Katsoulakis}]{kan2025stability}
Kan, K.; Li, X.; Zhang, B.~J.; Sahai, T.; Osher, S.; Kumar, K.; and
  Katsoulakis, M.~A. 2025.
\newblock Stability of Transformers under Layer Normalization.
\newblock arXiv:2510.09904.

\bibitem[{Karpathy(2025)}]{karpathy2025nanochat}
Karpathy, A. 2025.
\newblock nanochat: The Best {ChatGPT} that \$100 Can Buy.
\newblock GitHub repository, \url{https://github.com/karpathy/nanochat}.
\newblock Accessed: 2026-12-03.

\bibitem[{Kim et~al.(2025)Kim, Lee, Park, Oh, Kim, Yoo et~al.}]{kim2025periln}
Kim, J.; Lee, B.; Park, C.; Oh, Y.; Kim, B.; Yoo, T.; et~al. 2025.
\newblock {Peri-LN}: Revisiting Normalization Layer in the Transformer
  Architecture.
\newblock In \emph{International Conference on Machine Learning (ICML)}.

\bibitem[{Li et~al.(2024)Li, Fang, Smyrnis, Ivgi, Jordan, Gadre
  et~al.}]{li2024dclm}
Li, J.; Fang, A.; Smyrnis, G.; Ivgi, M.; Jordan, M.; Gadre, S.; et~al. 2024.
\newblock {DataComp-LM}: In Search of the Next Generation of Training Sets for
  Language Models.
\newblock In \emph{Advances in Neural Information Processing Systems (NeurIPS),
  Datasets and Benchmarks Track}.

\bibitem[{Li et~al.(2026)Li, Jiang, Sun, and Hu}]{li2026structural}
Li, S.; Jiang, K.; Sun, J.; and Hu, T. 2026.
\newblock The Structural Origin of Attention Sink: Variance Discrepancy, Super
  Neurons, and Dimension Disparity.
\newblock In \emph{International Conference on Machine Learning (ICML)}.

\bibitem[{Lin et~al.(2024)Lin, Tang, Tang et~al.}]{lin2024awq}
Lin, J.; Tang, J.; Tang, H.; et~al. 2024.
\newblock {AWQ}: Activation-aware Weight Quantization for On-Device {LLM}
  Compression and Acceleration.
\newblock In \emph{Proceedings of Machine Learning and Systems (MLSys)}.
\newblock Reprinted in \emph{GetMobile: Mobile Computing and Communications},
  28(4):12--17, 2024.

\bibitem[{Liu et~al.(2026)}]{liu2026ministral3}
Liu, A.~H.; et~al. 2026.
\newblock Ministral 3.
\newblock arXiv:2601.08584.

\bibitem[{Liu et~al.(2025)Liu, Zhao, Fedorov, Soran, Choudhary, Krishnamoorthi
  et~al.}]{liu2025spinquant}
Liu, Z.; Zhao, C.; Fedorov, I.; Soran, B.; Choudhary, D.; Krishnamoorthi, R.;
  et~al. 2025.
\newblock {SpinQuant}: {LLM} Quantization with Learned Rotations.
\newblock In \emph{International Conference on Learning Representations
  (ICLR)}.

\bibitem[{{Mistral AI}(2025)}]{mistral2025small3}
{Mistral AI}. 2025.
\newblock Mistral Small 3.
\newblock \url{https://mistral.ai/news/mistral-small-3}.
\newblock Accessed: 2026-12-03.

\bibitem[{{OLMo Team}(2025{\natexlab{a}})}]{olmo2025olmo2}
{OLMo Team}. 2025{\natexlab{a}}.
\newblock 2 {OLMo} 2 Furious.
\newblock In \emph{Conference on Language Modeling (COLM)}.

\bibitem[{{OLMo Team}(2025{\natexlab{b}})}]{olmo2025olmo3}
{OLMo Team}. 2025{\natexlab{b}}.
\newblock Olmo 3.
\newblock arXiv:2512.13961.

\bibitem[{Park et~al.(2025)Park, Lee, Yoon, Hwang, and Kang}]{park2025osp}
Park, J.; Lee, T.; Yoon, C.; Hwang, H.; and Kang, J. 2025.
\newblock Outlier-Safe Pre-Training for Robust 4-Bit Quantization of Large
  Language Models.
\newblock In \emph{Annual Meeting of the Association for Computational
  Linguistics (ACL)}.

\bibitem[{Penedo et~al.(2024)Penedo, Kydl{\'\i}{\v{c}}ek, Ben~Allal, Lozhkov,
  Mitchell, Raffel, von Werra, and Wolf}]{penedo2024fineweb}
Penedo, G.; Kydl{\'\i}{\v{c}}ek, H.; Ben~Allal, L.; Lozhkov, A.; Mitchell, M.;
  Raffel, C.; von Werra, L.; and Wolf, T. 2024.
\newblock The {FineWeb} Datasets: Decanting the Web for the Finest Text Data at
  Scale.
\newblock In \emph{Advances in Neural Information Processing Systems (NeurIPS),
  Datasets and Benchmarks Track}.

\bibitem[{Qiu et~al.(2025)Qiu, Wang, Zheng, Huang, Wen, Yang
  et~al.}]{qiu2025gated}
Qiu, Z.; Wang, Z.; Zheng, B.; Huang, Z.; Wen, K.; Yang, S.; et~al. 2025.
\newblock Gated Attention for Large Language Models: Non-linearity, Sparsity,
  and Attention-Sink-Free.
\newblock In \emph{Advances in Neural Information Processing Systems
  (NeurIPS)}, volume~38, 100092--100118.

\bibitem[{Queipo-de Llano et~al.(2026)Queipo-de Llano, Arroyo, Barbero, Dong,
  Bronstein, LeCun, and Shwartz-Ziv}]{queipo2026sinks}
Queipo-de Llano, E.; Arroyo, {\'A}.; Barbero, F.; Dong, X.; Bronstein, M.;
  LeCun, Y.; and Shwartz-Ziv, R. 2026.
\newblock Attention Sinks and Compression Valleys in {LLMs} are Two Sides of
  the Same Coin.
\newblock In \emph{International Conference on Learning Representations
  (ICLR)}.

\bibitem[{Shazeer(2020)}]{shazeer2020glu}
Shazeer, N. 2020.
\newblock {GLU} Variants Improve Transformer.
\newblock arXiv:2002.05202.

\bibitem[{So et~al.(2021)So, Ma{\'n}ke, Liu, Dai, Shazeer, and
  Le}]{so2021primer}
So, D.~R.; Ma{\'n}ke, W.; Liu, H.; Dai, Z.; Shazeer, N.; and Le, Q.~V. 2021.
\newblock Primer: Searching for Efficient Transformers for Language Modeling.
\newblock In \emph{Advances in Neural Information Processing Systems
  (NeurIPS)}.

\bibitem[{Son et~al.(2024)Son, Park, Han, Kim, and Lee}]{son2024cushioncache}
Son, S.; Park, W.; Han, W.; Kim, K.; and Lee, J. 2024.
\newblock Prefixing Attention Sinks can Mitigate Activation Outliers for Large
  Language Model Quantization.
\newblock In \emph{Conference on Empirical Methods in Natural Language
  Processing (EMNLP)}.

\bibitem[{Sun et~al.(2024)Sun, Chen, Kolter, and Liu}]{sun2024massive}
Sun, M.; Chen, X.; Kolter, J.~Z.; and Liu, Z. 2024.
\newblock Massive Activations in Large Language Models.
\newblock In \emph{Conference on Language Modeling (COLM)}.

\bibitem[{Xiao et~al.(2023)Xiao, Lin, Seznec, Wu, Demouth, and
  Han}]{xiao2023smoothquant}
Xiao, G.; Lin, J.; Seznec, M.; Wu, H.; Demouth, J.; and Han, S. 2023.
\newblock {SmoothQuant}: Accurate and Efficient Post-Training Quantization for
  Large Language Models.
\newblock In \emph{International Conference on Machine Learning (ICML)}.

\bibitem[{Xiao et~al.(2024)Xiao, Tian, Chen, Han, and
  Lewis}]{xiao2023streamingllm}
Xiao, G.; Tian, Y.; Chen, B.; Han, S.; and Lewis, M. 2024.
\newblock Efficient Streaming Language Models with Attention Sinks.
\newblock In \emph{International Conference on Learning Representations
  (ICLR)}.

\bibitem[{Xiong et~al.(2020)Xiong, Yang, He, Zheng, Zheng, Xing
  et~al.}]{xiong2020prenorm}
Xiong, R.; Yang, Y.; He, D.; Zheng, K.; Zheng, S.; Xing, C.; et~al. 2020.
\newblock On Layer Normalization in the Transformer Architecture.
\newblock In \emph{International Conference on Machine Learning (ICML)}.

\bibitem[{Yang et~al.(2025)Yang, Li, Yang, Zhang, Hui et~al.}]{yang2025qwen3}
Yang, A.; Li, A.; Yang, B.; Zhang, B.; Hui, B.; et~al. 2025.
\newblock {Qwen3} Technical Report.
\newblock arXiv:2505.09388.

\bibitem[{Zhang and Sennrich(2019)}]{zhang2019rmsnorm}
Zhang, B.; and Sennrich, R. 2019.
\newblock Root Mean Square Layer Normalization.
\newblock In \emph{Advances in Neural Information Processing Systems
  (NeurIPS)}.

\bibitem[{Zhang et~al.(2024)Zhang, Zeng, Wang, and Lu}]{zhang2024tinyllama}
Zhang, P.; Zeng, G.; Wang, T.; and Lu, W. 2024.
\newblock {TinyLlama}: An Open-Source Small Language Model.
\newblock arXiv:2401.02385.

\bibitem[{Zhu et~al.(2025)Zhu, Chen, He, LeCun, and Liu}]{zhu2025dyt}
Zhu, J.; Chen, X.; He, K.; LeCun, Y.; and Liu, Z. 2025.
\newblock Transformers without Normalization.
\newblock In \emph{Proceedings of the IEEE/CVF Conference on Computer Vision
  and Pattern Recognition (CVPR)}.

\end{thebibliography}

\clearpage
\appendix
\label{arxiv-appendix-start}

\setcounter{figure}{0}\setcounter{table}{0}
\renewcommand{\thefigure}{S\arabic{figure}}
\renewcommand{\thetable}{S\arabic{table}}

\noindent This appendix details the experimental protocols and extended empirical results
supporting the claims in the main text. We present the full training and evaluation setup
(\S\ref{app:setup}), the survey of public models (\S\ref{app:wild}),
the radial-bus mechanism experiments (\S\ref{app:mech}), and the coupling and reference
controls (\S\ref{app:controls}). Additionally, we document the training-dynamics protocol
(\S\ref{app:dyn}), the quality margins (\S\ref{app:margin}), the quantization grids
(\S\ref{app:quant}), the robustness experiments (\S\ref{app:robust}), and the boundary map
(\S\ref{app:boundaries}). The public code reproduces all results presented below, with its
\texttt{REPRODUCIBILITY.md} mapping each claim directly to its generating script.
Figures and tables numbered S1, S2, \dots{} are in this appendix; unprefixed numbers refer to the
main text.

\section{Training and evaluation setup}\label{app:setup}
\paragraph{Model.} We employ a decoder-only pre-norm Transformer architecture equipped with
RoPE using a base of $10^5$, a head dimension of $128$, and a model width of
$64\times\text{depth}$. The model incorporates a $\text{ReLU}^2$ MLP at a $4\times$
expansion ratio, logit softcapping at $15$, and RMS QK normalization in every model.
Both pre-normalization schemes under comparison, namely RMSNorm and \an{}, are parameter-free
and stateless, ensuring that no two models differ in parameter count. The variants are named by
where they sit on the amplitude budget of \S\ref{sec:method}: RMSNorm is its $A{=}0$ corner, \an{}
its default $A{=}1$, and \emph{unbounded} its $A{=}\infty$ corner, the raw read $x_t/c$. A budget is
written out only where another one, $A{=}2$, enters. Several experiments below were run on
unbounded and say so. We evaluate
six depths: d8 ($58.7$M parameters), d10 ($91.1$M), d12 ($135.3$M; the depth used for
main-text claims), d16 ($268.4$M), d20 ($477.1$M; width $1280$, $20$ layers, $10$ heads ---
the 0.48B model) and d24 ($780.1$M; the 0.78B model). Sequences consist of $2048$ tokens from the ClimbMix
dataset \citep{diao2025climb}, tokenized via a $32{,}768$-entry BPE vocabulary trained
on the same corpus; the corpus rows of Table~\ref{tab:ladder} train and score on DCLM and
FineWeb-Edu with the same tokenizer. These sequences are packed with BOS alignment using best-fit document
packing. Position~0 contains the single \texttt{<|bos|>} special token, which establishes
the anchor as an input-independent constant; \S\ref{app:controls} examines what happens
when this condition is relaxed. The model, the hybrid Muon+AdamW optimizer, and the
training recipe are adapted from the nanochat codebase \citep{karpathy2025nanochat};
the \bpb{} evaluation methodology follows the same source.

\paragraph{Optimization.} Matrix-shaped weights are trained with Muon at a learning rate
of $0.02$ (Newton--Schulz orthogonalized momentum with a Polar Express iteration and
per-neuron second-moment normalization). Embeddings and the output
head are optimized via AdamW with learning rates of $0.2$ and $0.004$, respectively. No weight
decay acts in the runs of this appendix: the matrices carry none, and the embedding and head decay
of the inherited recipe rounds away under bf16 weights. A separate check that applies it at the
recipe's strength leaves the d12 margin unchanged ($-0.00333$ vs $-0.00338$, four seeds).
The optimization follows a three-stage schedule starting with a linear warmup of $40$ steps,
followed by a constant phase, and concluding with a linear warmdown over the final $65\%$
of steps to $5\%$ of the peak learning rate. The training horizon corresponds to the
natural Chinchilla horizon for each depth, where the target token count equals $12\times$
the number of scaling parameters, and the global batch size scales according to the relation
$B \propto D^{0.383}$. For the d20 configuration, this setup translates to $4980$ steps
and $5.22$B tokens. All training runs are conducted in bf16 precision with a method-neutral
skip-on-non-finite guard active in every run (a verified no-op on finite runs); skip
counts are reported wherever they are non-zero.

\paragraph{Pairing and metrics.} Every comparative analysis uses three seeds, specifically
$42$, $123$, and $456$, in a paired configuration. Both models of a pair share the same
initialization seed, data ordering, code version, and training recipe. The primary evaluation
metric is the validation bits-per-byte (\bpb{}) on held-out ClimbMix ($\downarrow$ better).
Margins in this appendix are each run's evaluation at the end of training; the size ladder of
Table~\ref{tab:ladder} re-scores every size on one shared $10.5$M-token validation set, which
moves the margins of Table~\ref{tab:depth} by at most $0.0003$.
Paired margins are reported with per-seed signs alongside
a $t$-statistic computed on the paired differences ($\mathrm{df}=2$).
We adopted this strict rule, one code version and one recipe per comparison, after observing that
baselines trained on different versions of the same code can exhibit discrepancies larger than the
physical effects under test. Consequently, every table in this appendix represents a matched
set under this discipline unless explicitly labeled otherwise.

\section{The survey of public models}\label{app:wild}
\paragraph{The magnitude probe.} We employ a single frozen forward-only probe over $157$
public checkpoints, which comprise $35$ final models across ten lineages (detailed in
Table~\ref{tab:wildmodels}) and fourteen intermediate-checkpoint training ladders. Every model
processes the same raw text, drawn from the same held-out corpus used for our primary
evaluations, through its own tokenizer. These sequences are EOS-joined and packed into
$32$ blocks of exactly $2048$ tokens to mimic pretraining conditions. Notably, we perform
no BOS insertion, ensuring that position~0 carries arbitrary stream content and that first-token
statistics represent empirical findings rather than artifacts of a convention. For each
block-input layer, we record the per-position residual RMS, the cross-sample coefficient of
variation of $\mathrm{rms}(x_0)$, the induced gain defined as
$g_t = \mathrm{rms}(x_t)/\mathrm{rms}(x_0)$, the peak absolute activation entering any
linear layer, and the position and token identity of the per-sample RMS maximum. The \textbf{magnitude}
statistic presented in Figure~\ref{fig:wild} is defined as the peak over block-input layers of the mean
first-token RMS divided by the median content RMS for positions greater than or equal to
$64$. Architectural factors, including read norm, write norm, QK norm, sliding window,
and NoPE, are extracted directly from each checkpoint's parameter names and configuration
files, and subsequently verified against the reference implementation of each model family
rather than assumed from family labels.

\paragraph{The valve probe.} The \textbf{valve} statistic is defined as the mean attention mass on
position~0, represented by $\mathrm{mass}(\ell) = \mathrm{mean}_{b,h,q}\,A(b,h,q,0)$,
which is captured on $8$ sequences of $2048$ tokens by a forward hook on eager attention
that reduces each layer's four-dimensional tensor of shape $B\times H\times T\times T$
to scalars in place to maintain a peak memory footprint of a single layer. In-house experimental
models are measured through the same accumulator using a softmax recomputation validated against
the fused attention kernel. Token-carried sinks are distinguished from position-carried sinks by
attributing attention mass to token identity, excluding position~0, and by using a
distant-query statistic defined as the mean over queries $q \geq k+64$. This formulation
renders early and late keys comparable while excluding recency effects.

\begin{table*}[t]\centering\small
\setlength{\tabcolsep}{4.5pt}
\begin{tabular}{lccc r r r @{\hspace{18pt}} lccc r r r}
\toprule
model & rd & wr & QK & mag. & valve & tok$_{10}$ & model & rd & wr & QK & mag. & valve & tok$_{10}$ \\
\midrule
Pythia 160M   & \checkmark & --- & --- & $18.8$  & .084 & .42 & Qwen3 0.6B      & \checkmark & --- & \checkmark & $513.4$ & .763 & .11 \\
Pythia 410M   & \checkmark & --- & --- & $51.0$  & .295 & .40 & Qwen3 1.7B      & \checkmark & --- & \checkmark & $479.1$ & .742 & .11 \\
Pythia 1B     & \checkmark & --- & --- & $45.1$  & .203 & .41 & Qwen3 4B        & \checkmark & --- & \checkmark & $197.5$ & .753 & .17 \\
Pythia 1.4B   & \checkmark & --- & --- & $33.1$  & .244 & .42 & Qwen3 8B        & \checkmark & --- & \checkmark & $186.4$ & .703 & .17 \\
Pythia 2.8B   & \checkmark & --- & --- & $15.4$  & .156 & .56 & Gemma-2 2B      & \checkmark & \checkmark & --- & $1.2$ & .002 & .21 \\
Pythia 6.9B   & \checkmark & --- & --- & $29.9$  & .233 & .44 & Gemma-2 9B      & \checkmark & \checkmark & --- & $1.3$ & .002 & .21 \\
Pythia 12B    & \checkmark & --- & --- & $25.0$  & .277 & .40 & Gemma-2 27B     & \checkmark & \checkmark & --- & $1.4$ & .003 & .26 \\
OLMo-1 1B     & \checkmark & --- & --- & $149.3$ & .400 & .38 & Gemma-3 1B      & \checkmark & \checkmark & \checkmark & $1.1$ & .002 & .35 \\
OLMo-1 7B     & \checkmark & --- & --- & $340.2$ & .649 & .26 & Gemma-3 4B      & \checkmark & \checkmark & \checkmark & $1.3$ & .002 & .40 \\
SmolLM 1.7B   & \checkmark & --- & --- & $76.5$  & .072 & .61 & Gemma-3 12B     & \checkmark & \checkmark & \checkmark & $1.6$ & .004 & .51 \\
SmolLM2 1.7B  & \checkmark & --- & --- & $193.3$ & .319 & .53 & Gemma-3 27B     & \checkmark & \checkmark & \checkmark & $2.1$ & .030 & .55 \\
SmolLM3 3B    & \checkmark & --- & --- & $170.5$ & .735 & .09 & OLMo-2 1B       & --- & \checkmark & \checkmark & $2.8$  & .009 & .51 \\
TinyLlama 1.1B$^{\ddagger}$ & \checkmark & --- & --- & $163.2$ & .868 & .23 & OLMo-2 7B & --- & \checkmark & \checkmark & $1.2$  & .096 & .43 \\
Mistral-7B    & \checkmark & --- & --- & $263.5$ & .361 & .47 & OLMo-2 13B      & --- & \checkmark & \checkmark & $1.2$  & .126 & .49 \\
Ministral-3 3B  & \checkmark & --- & --- & $273.0$ & .702 & .13 & OLMo-2 32B    & --- & \checkmark & \checkmark & $10.9$ & .005 & .34 \\
Ministral-3 8B  & \checkmark & --- & --- & $191.8$ & .749 & .13 & OLMo-3 7B     & --- & \checkmark & \checkmark & $1.2$  & .041 & .41 \\
Ministral-3 14B & \checkmark & --- & --- & $351.2$ & .787 & .13 & OLMo-3 32B    & --- & \checkmark & \checkmark & $1.4$  & .029 & .46 \\
Mistral-Small 24B & \checkmark & --- & --- & $185.4$ & .722 & .13 & DeepSeek-V2-Lite & \checkmark & --- & --- & $456.1$ & .252 & .37 \\
\bottomrule
\end{tabular}
\caption{The $35$ public finals, per model, plus TinyLlama's final release.
$^{\ddagger}$listed for completeness --- it anchors the delimiter-carried sink discussed in
\S\ref{sec:limits} and contributes a training ladder, but is excluded from the
$35$-final cohort statistics because mid-run data-mixture changes and restarts make its
provenance non-comparable across checkpoints. Every column uses the packed protocol (position~0
holds arbitrary stream content). rd/wr/QK: norm on the sublayer input (read), on
its output before the residual add (write), and learnable QK normalization, each read off the
checkpoint's own parameters. mag.: peak first-token sink ratio (the Figure~\ref{fig:wild} statistic).
valve: peak mean attention mass on position~0. tok$_{10}$: share of all attention mass
absorbed by the ten most-attended token types --- the token-carried valve. Every model without
a write norm sinks at $15$--$513\times$; every model with one sits at $1.1$--$2.8\times$
except OLMo-2 32B ($10.9\times$, the inverse case discussed in \S\ref{sec:problem}). Gemma's near-zero
position-0 valve coexists with heavy token-carried sinks (tok$_{10}$ up to $.55$; the survey's
largest is $.61$): the demand is met off the structural host.}\label{tab:wildmodels}
\end{table*}

\paragraph{The three attention carriers.} By sweeping the leading and trailing
ten positions with the distant-query statistic and attributing the remainder to token identity,
we separate three distinct mechanisms. The structural mechanism at position~0
exhibits a mass of $0.005$ to $0.49$ with a cross-sequence coefficient of variation of
$0.01$ to $0.19$ in $17$ of $19$ attention-probed pre-Gemma final models.
Here, the attention mass remains stationary while the occupying token varies, closely tracking
the norm placement with pre-norm models yielding $0.038$ to $0.494$ compared to write-norm
models yielding $0.005$ to $0.065$. The semantic mechanism, associated with EOS and delimiters,
exhibits a mass of $0.014$ to $0.105$ with a position-independent far-to-mid position ratio
of $1.0$ to $1.8\times$, showing no cohort dependence. The tail mechanism, spanning the last
ten positions, remains three to four orders of magnitude below position~0 in every model,
indicating that it does not function as a sink in any configuration. The top-10 token types
absorb $2.9$ to $3.8\times$ their frequency share in write-norm models compared to
$0.6$ to $2.5\times$ in pre-norm models, with a Spearman correlation between position-0 mass
and token concentration of $-0.85$. This indicates that the two carriers trade off and that
every model constructs a valve, with only the underlying carrier shifting. Position~0 represents
a structural property rather than a BOS convention. For instance, Qwen3 lacks a BOS token in
its vocabulary yet allocates $0.40$ to $0.49$ of all attention mass to position~0 with a
coefficient of variation of $0.02$ to $0.05$, where a different ordinary token occupies the
slot in each sequence. Conversely, Mistral and TinyLlama both prepend a BOS token but exhibit
opposite behaviors, with position-0 coefficients of variation of $0.92$ versus $0.46$,
demonstrating that the sink resides on delimiters in Mistral and on the position itself in TinyLlama.

\paragraph{The quantization driver.} Raw peak absolute activations do not separate
the cohorts, yielding a median of $1{,}196$ without a write norm compared to $567$ with one.
Indeed, the single largest raw activation across the survey, measuring $497{,}344$, belongs
to Gemma-3 27B, a model with no sink and a deliberately large residual stream.
Instead, the critical metric that a per-tensor scale must accommodate is the peak activation
divided by the median content RMS of the same layer. This ratio yields a median of $8{,}834$
for models without a write norm ($n = 22$) versus $114$ for models with a write norm
($n = 13$), establishing the $77\times$ separation discussed in \S\ref{sec:problem}, with overlapping tails.

\paragraph{The training ladders.} We analyze fourteen training ladders spanning from $2$B to
$4.4$T tokens. Resolved by layer, the amplitude climb exhibits two distinct phases. First,
the band opens early. At the earliest public revision, no model has a single block exceeding
$3\times$, yet within $6\%$ to $10\%$ of each run, the write-free ladders exceed
$3\times$ across $75\%$ to $97\%$ of their blocks, representing $90\%$ of their ultimate
width. Second, the band deepens in place. The peak amplitude reaches $90\%$ of its final value
only at the last revision, while its depth location drifts from the $3\%$ to $12\%$ range
to the $19\%$ to $31\%$ range. Extended training simply amplifies the sink. For example,
OLMo-1 7B increases from $2\times$ to $340\times$ over $2.7$T tokens, and TinyLlama
continues to rise at $3$T tokens. Meanwhile, the cross-sample coefficient of variation of
$\mathrm{rms}(x_0)$ collapses wherever amplitude is constructed, decreasing from $0.20$
to $0.004$ for Pythia-410M. This indicates that the optimizer is constructing a
content-independent per-layer constant at the structurally privileged position. Consequently,
the surveyed pre-norm models naturally develop the exact emergent anchor whose magnitude
\an{} repurposes as its divisor.

\paragraph{The three norms.} The survey factors
are observational, but a $2\times2$ factorial design over read and QK norms at write$=1$,
combined with the baseline write$=0$ model, closes the identification gap (Table~\ref{tab:factorial}).
All configurations use the d8 depth with three seeds and one code version. The write norm
governs the residual sink, reducing it from $21.9\times$ to a range of $1.4\times$ to
$2.2\times$ across all four read and QK configurations, while barely affecting the activation
outlier. Conversely, the read norm governs the activation outlier entering the linear layers,
which shifts from $288$ to $3{,}552$ when removed at QK$=1$, and from $185$ to $22{,}059$
at QK$=0$, while having negligible impact on the residual sink. Finally, the read norm and
QK norm act as substitutes for trainability. Removing either norm individually increases the
validation loss by $+0.001$ to $+0.005$ \bpb{}, whereas removing both results in a severe
increase of $+0.320$ \bpb{}. This interaction is two orders of magnitude larger than either
main effect, and the resulting collapse is silent, characterized by zero skips and no loss spikes,
meaning the model simply converges to a substantially worse optimum. This explains why a
read-side norm is the appropriate tool for the per-tensor quantization claim, as the
quantity that destabilizes per-tensor scaling is governed by the read-side norm.

\begin{table}[t]\centering\small
\setlength{\tabcolsep}{2.6pt}
\begin{tabular}{lccrrrr}
\toprule
variant & rd & QK & \bpb{} & sink & act $|$max$|$ & W8A8 $\Delta$ \\
\midrule
RMSNorm          & \checkmark & \checkmark & 0.9656 & 21.9$\times$ & 1292 & $+$0.0495 \\
sandwich         & \checkmark & \checkmark & 0.9783 & 2.2$\times$  & 288  & $+$0.0059 \\
wr$+$rd, no QK   & \checkmark & ---        & 0.9830 & 2.1$\times$  & 185  & $+$0.0083 \\
wr only, QK      & ---        & \checkmark & 0.9794 & 1.4$\times$  & 3552 & $+$0.0097 \\
wr only, no QK   & ---        & ---        & 1.2987 & 1.5$\times$  & 22059 & $+$0.0076$^{\dagger}$ \\
\bottomrule
\end{tabular}
\caption{The write-norm factorial (d8, 3 seeds, one code version; all rows except the first have a
write norm). The write governs the residual sink, the read governs the activation outlier,
and read/QK norms are trainability substitutes (bottom row: removing both costs $+0.32$
\bpb{}). $^{\dagger}$Not comparable: measured against that variant's own already-broken fp16
baseline; its act $|$max$|$ of $22{,}059$ is the meaningful number.}\label{tab:factorial}
\end{table}

\paragraph{The in-house models.} Our matched pairs, evaluated using the
same two statistics, demonstrate a magnitude reduction from $73.6\times$ to $4.6\times$
at d12 with three seeds, and from $163.9\times$ to $11.7\times$ at d20. Meanwhile, the
position-0 valve shifts only slightly from $0.096$ to $0.090$ (a $6\%$ decrease at d12)
and from $0.136$ to $0.094$ at d20. Token concentration remains stable at $0.87$ to
$1.01\times$ of the frequency share in every model, contrasted with $2.9$ to $3.8\times$
for the surveyed write-norm models. These results indicate that \an{} neither preserves the
pathological magnitude nor relocates the valve onto token identity. The attention probe
re-packs $8$ distinct sequences, so its magnitude readings differ slightly from those of
the $32$-block probe behind the $64.7\times$ (d12) and $160.6\times$ (0.48B) of
\S\ref{sec:exp}; both probes agree on the relative ratio between the models. A control experiment
completes this dissociation: when re-probed with arbitrary content at
position~0 under the survey protocol, our position-0 attention mass collapses to $0.0018$,
which is below the uniform baseline, confirming that our valve is carried by the BOS token
rather than the position itself. A second \an{} run at each seed, launched as unbounded
but trained with the default budget, reproduces the \an{} readings ($4.7\times$, $0.0898$,
and $1.01\times$). It is a rerun check: unbounded was not probed this way.

\section{The radial-bus mechanism}\label{app:mech}
We decompose the residual stream into a \emph{radial bus} represented by
$\rho^{\ell} = (\lVert x_{1,\ell}\rVert, \dots, \lVert x_{T,\ell}\rVert)$ and an angular
(directional) part. Under RMS QK normalization, the attention scores are computed on the sphere,
meaning the two pre-normalization schemes under comparison differ \emph{only} in the information
that reaches the sublayers through $\rho$. Specifically, \an{} delivers the priced gain
$\hat g_t$, whereas RMSNorm delivers nothing. This formulation yields three testable predictions.
First, the trunk should carry usable radial structure only under pricing. Second, this benefit
should be mediated primarily by the \emph{value} path, which is the only remaining
magnitude-sensitive consumer. Third, the associated penalties should divide into a conditioning
class that fades with depth and a write-corruption class that grows. Our empirical results
confirm all three predictions. The radial-bus probe, the value-path test and the depth
discriminator below anchor with unbounded; at d12, Table~\ref{tab:radial} finds \an{}
indistinguishable from it on every radial signature.

\begin{figure}[t]\centering
\includegraphics[width=\linewidth]{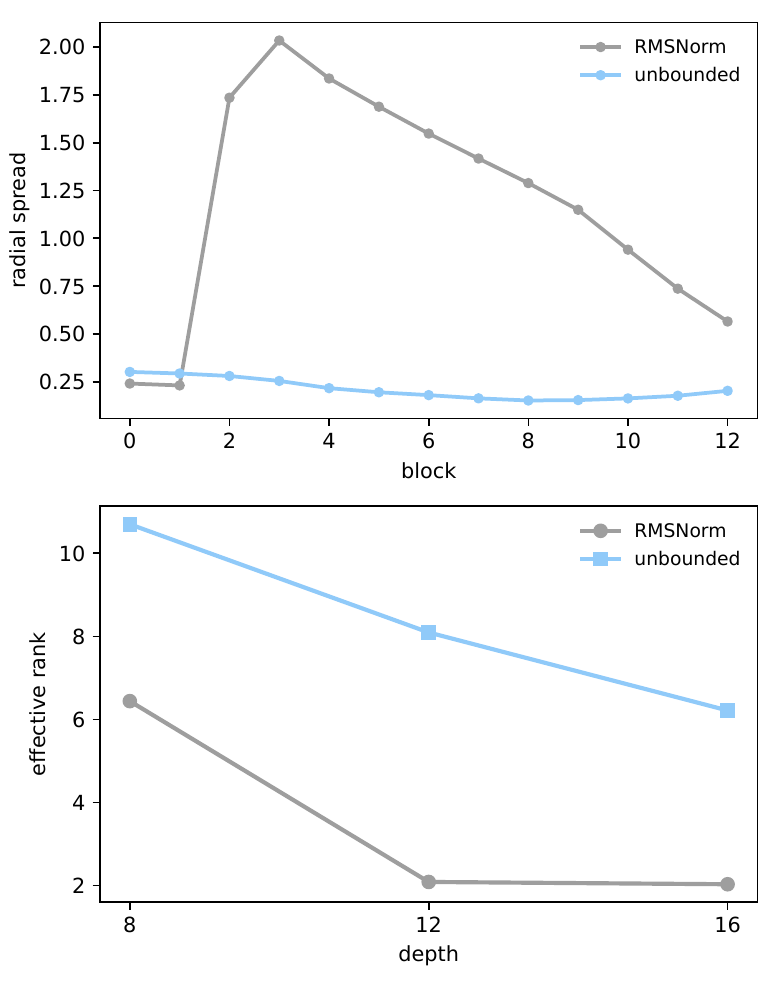}
\caption{The radial bus, measured (forward-only, 3 seeds). \emph{Top:} radial concentration
at d12 --- cross-token radial spread $\mathrm{CV}(\rho)$ per block; unbounded concentrates
monotonically through the trunk while RMSNorm \emph{anti}-concentrates, spiking at the
sink-formation layer. \emph{Bottom:} the effective-rank gap widens with depth --- trunk
effective rank (participation ratio of the content-token matrix) vs depth, with RMSNorm's
trunk collapsing onto the sink direction. The anchored model is unbounded;
Table~\ref{tab:radial} shows \an{} is
statistically indistinguishable from it on all three signatures.}\label{fig:radial}
\end{figure}

\begin{figure}[t]\centering
\includegraphics[width=\linewidth]{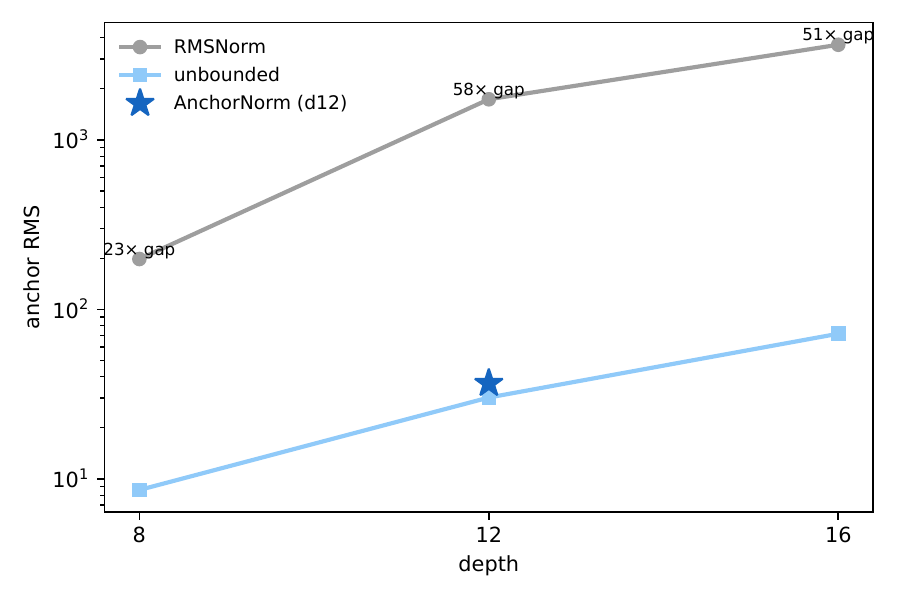}
\caption{The sink grows with depth under RMSNorm (trunk-mean first-token RMS, log scale) and
is priced out under unbounded; the star is \an{} at d12.
Deeper RMSNorm models build strictly bigger sinks.}\label{fig:sinkdepth}
\end{figure}

\begin{table}[t]\centering\small
\setlength{\tabcolsep}{4pt}
\begin{tabular}{llrrr}
\toprule
depth & model & $\alpha$ & trunk rank & sink \\
\midrule
d8  & RMSNorm & $-0.22$ & 6.44 & 263 \\
d8  & unbounded & $+0.27$ & 10.70 & 28 \\
d12 & RMSNorm & $-0.14$ & 2.09 & 2164 \\
d12 & unbounded & $+0.26$ & 8.09 & 174 \\
d16 & RMSNorm & $+0.03$ & 2.03 & 5259 \\
d16 & unbounded & $+0.22$ & 6.22 & 450 \\
\midrule
d12 & RMSNorm & $-0.10$ & 2.63 & 1592 \\
d12 & \textbf{\an{}} & $+0.21$ & \textbf{8.25} & \textbf{36.6} \\
d12 & unbounded & $+0.26$ & 8.09 & 31.2 \\
\bottomrule
\end{tabular}
\caption{Radial-bus summary (3-seed means). $\alpha$: exponent of
$\mathrm{CV}(\rho)\sim\ell^{-\alpha}$ through the trunk (positive $=$ concentrates; $R^2
\approx 0.7$ for every \an{} and unbounded fit, $\approx 0$ for RMSNorm); trunk rank: mean participation
ratio over interior blocks; sink: last-block (top group) or trunk-interior (bottom group,
matched set of three) first-token RMS. The bottom group shows \an{}
owns the mechanism --- sink, rank, and concentration are statistically indistinguishable
between \an{} and unbounded. At the very last block both models collapse toward the head
(the claim is about the trunk). At d20 RMSNorm's trunk falls to rank $1.7$ vs $4.2$ under
\an{} (Figure~\ref{fig:family}).}\label{tab:radial}
\end{table}

\paragraph{Value-path mediation.} Under RMS QK normalization, the preserved magnitude of the
anchor can influence the loss only through the representations that attention \emph{mixes},
namely the value vectors, whose per-token scalar $g_t$ survives. Forcing RMSNorm onto the
value path strips this scalar, which should theoretically eliminate the pre-attention benefit.
To test this, we design a clean $2\times2$ factorial experiment where the pre-attention norm
is selected from $\{\text{RMSNorm}, \text{unbounded}\}$ and the V-norm is selected from
$\{\text{raw}, \text{RMS}\}$, using the d8 depth across three seeds, with all four variants
trained in a single session and zero skips. The pre-attention anchor benefit measures
$-0.00220$ under the
raw V configuration but collapses to $-0.00026$ under the RMS-V configuration. This interaction
of $+0.00194$ removes \textbf{88\%} of the benefit across all three seeds.
The control behaves as expected: RMS-V introduces a cost of $+0.00176$ on
RMSNorm across all three seeds, confirming that the value path is load-bearing.
A small residual survives across all three seeds ($t{\approx}{-}2.3$) even though exact
arithmetic predicts zero; the likely source is bf16 trajectory divergence, so we claim
dominant rather than exclusive mediation.

\paragraph{The depth discriminator.} Our theoretical framework categorizes the two known
penalties of anchoring into distinct classes with opposing depth behaviors. First, a \emph{conditioning}
penalty arises because anchoring the pre-MLP norm perturbs the per-token $\text{ReLU}^2$ by
the residual spread, which decreases with depth under pricing, so this penalty should fade.
Second, a \emph{write-corruption} penalty occurs because an anchor on the trunk norm corrupts
the shared channel read by every subsequent layer, so it should grow. When scaling
from d8 to d12 across three seeds each, we observe that the conditioning penalty is halved,
shifting from $+0.00174$ to $+0.00092$, representing a factor of $0.53$. Conversely, the
write-corruption penalty doubles, shifting from $+0.00925$ to $+0.01929$, representing
a factor of $2.09$ with $t{=}12.5$. Meanwhile, the functional pre-attention benefit remains
depth-stable, shifting from $-0.00226$ to $-0.00184$ ($3/3$ seeds at both
depths). This represents a $4\times$ divergence in opposite directions, exactly as predicted.
The core empirical claim rests on these opposing trends rather than the statistical significance
of either individual $t$-statistic.

\paragraph{The denominator decomposition.} A forward-only probe on the three d12 models
decomposes position-0 attention into its constituent drivers, as detailed in Table~\ref{tab:denom}.
The \emph{direction} of the attention read, which represents the alignment of the position-0 key
with the query subspace, is shared by all three models. In contrast, the value-magnitude
ratio, representing the radial bus at the value read, is the only quantity that distinguishes
them. The functional sink operates as a directional escape valve that the model constructs
regardless of the normalization scheme. The critical effect of pricing is to prevent unbounded
magnitude from propagating through this channel.

\begin{table}[t]\centering\footnotesize
\setlength{\tabcolsep}{1.6pt}
\begin{tabular}{lrrrrr}
\toprule
model & abst. & align & $\cos(q,k_0)$ & $v_0$ ratio & mass \\
\midrule
RMSNorm      & $+0.159$ & $+0.730$ & $+0.062$ & 0.754 & 0.054 \\
\an{}      & $+0.114$ & $+0.707$ & $+0.063$ & 1.364 & 0.047 \\
unbounded    & $+0.001$ & $+0.682$ & $+0.066$ & 1.339 & 0.040 \\
\bottomrule
\end{tabular}
\caption{Denominator decomposition (d12, 3-seed trunk means). abst.: correlation of
position-0 mass with head abstention; align: correlation with key--query alignment, the
directional driver shared by all models; $v_0$ ratio: position-0 value magnitude over content
values, i.e.\ the radial bus, and the only column that separates the models. The unbounded
model's deep layers overflow in this probe (NaN-excluded means), one more instance of the
fragility the bound removes.}
\label{tab:denom}
\end{table}

\section{Coupling controls and the reference}\label{app:controls}
\paragraph{Learned scalar and detached divisor.} To address the potential reductionist argument
that a per-token gain against a constant reference is equivalent to a learnable per-layer
temperature, we conduct a control experiment as detailed in Table~\ref{tab:controls}.
Both controls are paired with RMSNorm and with unbounded, the anchored model of this experiment.
Under the \emph{learned scalar} configuration, we augment RMSNorm with a free learnable
per-layer and per-sublayer gain defined as $\exp(-c)$
applied to the normalized sublayer input, with $c$ initialized at $0$ and optimized via AdamW
with no weight decay. This configuration fails to reproduce any of the four characteristic signatures
of the anchor divisor. Specifically, the performance margin is statistically indistinguishable from zero,
measuring $-0.00002$ with per-seed values of $+0.0004$, $-0.0013$, and $+0.0008$.
Furthermore, the magnitude sink returns in full, yielding anchor RMS values of $278$, $297$,
and $351$ across seeds, which equal or exceed the baseline value of $263$ in every seed.
The activation outlier also exceeds the baseline in all three seeds, measuring $1848$ versus
$1417$, and the per-tensor INT8 quantization performance degrades more severely than the
baseline ($+0.086$ versus $+0.058$). These results demonstrate
that the self-regulating equilibrium requires the divisor to be the actual magnitude of the
reference token. Because a static scalar lacks such a fixed point, the sink reforms.
Under the \emph{detached divisor} configuration, we evaluate unbounded with a stop-gradient
operation applied to the divisor, formulated as $x/\mathrm{detach}(\mathrm{rms}(x_0))$,
which preserves the forward recomputation while cutting the gradient path through the divisor.
Under this setup, two of the three seeds fail to train outright, yielding validation bits-per-byte
(\bpb{}) values of $1.09$ and $1.12$ compared to the typical baseline of approximately
$0.985$. Although the single successful seed tames the sink, yielding an anchor RMS of $42$,
an outlier of $440$, and a post-training quantization (PTQ) degradation of $+0.006$,
which confirms that the forward recomputation alone suppresses the massive
activation \citep{sun2024massive}, it
loses the entire quality margin, resulting in a loss of $+0.0012$ compared to
RMSNorm. This indicates that the gradient path through the divisor is load-bearing for
both optimization stability and the performance margin, and a free parameter sharing the same
converged value cannot substitute for it. The bound is orthogonal to this
dissociation: \an{} keeps the same gradient-coupled divisor and
exhibits all four signatures, so the refutation transfers to it directly.

\begin{table}[t]\centering\small
\setlength{\tabcolsep}{2.0pt}
\begin{tabular}{lrrrr}
\toprule
variant & $\Delta$\bpb{} & sink & act $|$max$|$ & W8A8 $\Delta$ \\
\midrule
RMSNorm         & ---        & 263 & 1417 & $+$0.058 \\
unbounded       & $-$0.00173 & \textbf{28} & \textbf{391} & $+$0.020 \\
learned scalar  & $-$0.00002 & 309 & 1848 & $+$0.086 \\
detached        & unstable$^{*}$ & 42$^{*}$ & 440$^{*}$ & $+$0.006$^{*}$ \\
\bottomrule
\end{tabular}
\caption{The coupling controls (d8, 3 seeds; the anchored model is unbounded). A free per-layer
scalar reproduces none of its signatures; cutting the divisor's gradient destabilizes training.
$^{*}$Healthy-seed values; $2/3$ seeds fail to train (\bpb{} $1.09/1.12$).}
\label{tab:controls}
\end{table}

\paragraph{Reference choice.} We evaluate four distinct choices for the reference $c$,
all under \an{}'s bound at the d8 depth across three seeds and paired
against RMSNorm. The structural fixed point using the \texttt{BOS} token achieves
the best performance, yielding a margin of $-0.00284$ across all three seeds. Conversely,
using an arbitrary content-token anchor degrades performance by $+0.00210$ in two of three seeds.
Using the full-sequence context mean as an anchor also degrades performance by $+0.00223$
across all three seeds, despite the non-causal nature of this approach, which allows an unfair
look-ahead into future tokens. Finally, using a causal running mean results in a performance
loss of $+0.00179$. These findings indicate that low cross-sample variance is a necessary
but insufficient condition for the benefit. Although the pooled mean exhibits low variance,
it still degrades performance because pooling dilutes the self-regulation mechanism by a factor
of approximately $T$, and this dilution ultimately reverses the sign of the performance margin.

\paragraph{No-BOS packing.} Retraining the d12 pair using stream-cut
packing, where position~0 contains whichever token the boundary cut lands on, renders the
anchor content-dependent with an anchor coefficient of variation of $0.036$ to $0.218$
instead of being identically zero. This modification eliminates \textbf{73\%} of the performance
margin, which shifts from $-0.00316$ ($3/3$ seeds) to $-0.00086$ ($2/3$ seeds), and
reverses the quantization benefits. Specifically, naive per-tensor W8A8 quantization degradation
shifts from being $7.0\times$ better than RMSNorm ($+0.019$ versus $+0.133$
across all three seeds) to being $6.5\times$ worse ($+0.235$ versus $+0.036$ across all
three seeds), with the activation outlier flipping accordingly from $4.3\times$ lower to
$6.0\times$ higher. Meanwhile, the per-token quantization control remains stable across
both models and both packing regimes, hovering between $+0.0020$ and $+0.0022$.
This stability confirms that the activation outlier is the sole driving mechanism behind the
observed degradation. This experiment serves as the causal counterpart to the reference-choice
ablation, demonstrating that the proposed method relies precisely on the input-independent
fixed point that causal attention naturally establishes at position~0.

\section{Training dynamics}\label{app:dyn}
\begin{figure}[t]\centering
\includegraphics[width=\linewidth]{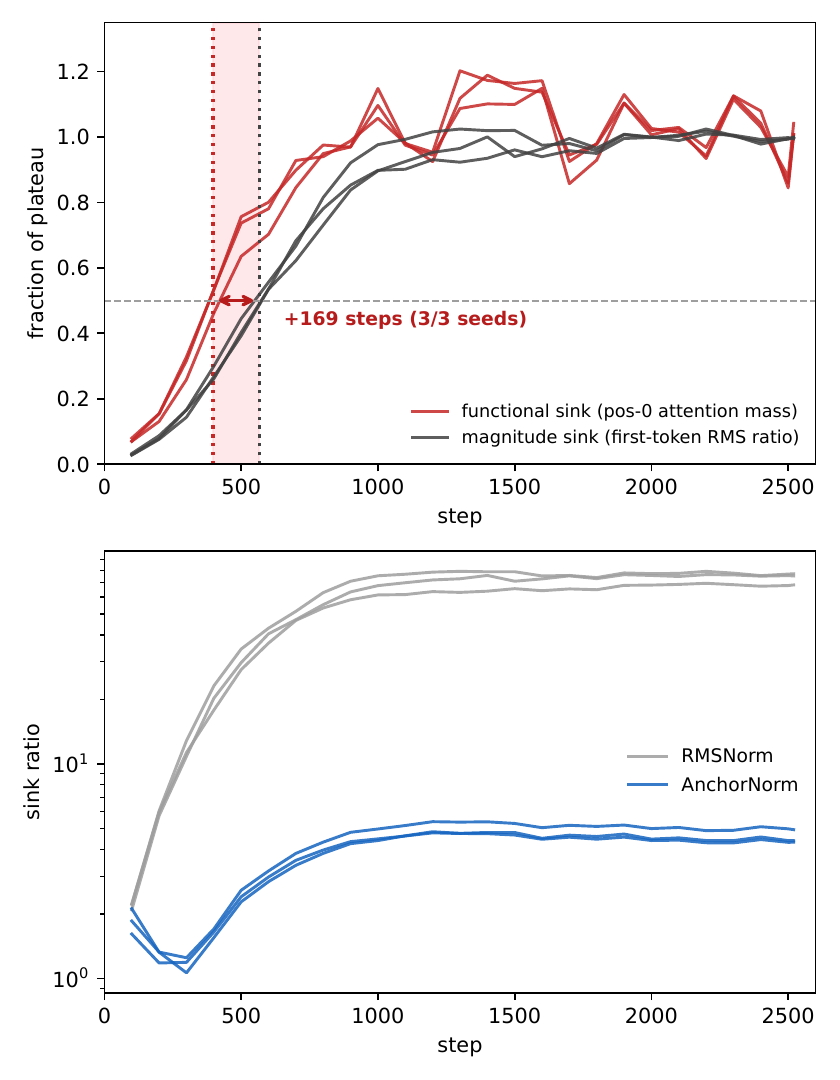}
\caption{\emph{Top:} the ordering --- demand forms first. In the RMSNorm model both series are
normalized by their own late plateau, so the horizontal gap \emph{is} the lead: the functional
valve (position-0 mass) half-rises $169$ steps before the magnitude that later occupies it,
$3/3$ seeds. \emph{Bottom:} the intervention --- only magnitude is priced away. The magnitude
trajectories (peak first-token sink ratio, log scale): pricing removes the accretion
($16.2\times$ endpoint separation) while the valve trajectories (top) do not depend on the model.}\label{fig:dyn}
\end{figure}

\paragraph{Protocol.} Three d12 models retrained at seeds $42/123/456$ with a checkpoint every
$100$ steps: RMSNorm, \an{}, and a third model launched as unbounded that inherited the default
budget, so it is a second \an{} replicate. This setup yields $26$ revisions per run
across $9$ runs, totaling $234$ probed revisions, with zero skipped steps anywhere.
Settings are identical to the depth-ladder runs apart from the checkpoint interval, and the finals
reproduce them (paired margin $3/3$ negative, mean $-0.00316$, on the published $-0.00353$).
Each saved revision is re-evaluated through
both the survey's magnitude probe and the validated softmax recomputation to measure the
attention mass on position~0. Half-rise steps are interpolated on the raw per-revision
series against each series' own late plateau, defined as the mean of the last five revisions.
Crossings therefore carry a maximum uncertainty of $\pm 1$ revision, corresponding
to $\pm 100$ steps. The attention statistic is computed using a single sequence per revision,
representing a mean over the batch, heads, and queries, which accounts for the $\pm 0.01$
plateau jitter observed in Figure~\ref{fig:dyn}.

\paragraph{The ordering.} Within the RMSNorm model, the emergence of the
functional sink consistently precedes that of the magnitude sink across all seeds and at every
fraction of the rise curve. Furthermore, this lead expands as the values rise, measuring a
three-seed mean lead of $+110$ steps at $25\%$ of the plateau, $+169$ steps at $50\%$,
$+227$ steps at $75\%$, and $+271$ steps at $90\%$, with all twelve contrasts
positive. This temporal ordering holds in all nine runs and in both normalizations: the mean half-rise
lead is $+169$ steps for RMSNorm and $+99$ and $+82$ steps for the two \an{}
replicates. This indicates that the functional demand for a sink forms early in training under
either pre-normalization, whereas the choice of pre-normalization determines whether the
residual-stream magnitude is subsequently permitted to accumulate at that position. Additionally, the
two sinks localize at different depths. Under RMSNorm, the magnitude sink peaks in the
early-trunk layers, reaching $75\times$ at layer 3 and decaying to $27\times$ by layer 11,
whereas the attention mass on position~0 peaks in the late-trunk layers, hovering between
$0.16$ and $0.17$ at layers 9 to 11 while remaining near the uniform floor at layers 0 and 1. Under
\an{}, the magnitude profile remains flat across all layers, while the
late-trunk attention mass is slightly higher than that of RMSNorm, measuring
$0.166$ versus $0.140$. These temporal, spatial, and interventional dissociations agree.

\paragraph{The 0.48B model and the clock.} The d20 pair, evaluated at seed $42$
over its natural training horizon with $39$ checkpoints saved on a quarter-octave token grid
to densely sample the early rise phase, reproduces its published final performance with a margin
of $-0.00259$ compared to the three-seed mean of $-0.00248$. This setup confirms the
temporal ordering at $0.48$B tokens, where the functional half-rise occurs at step $399$
and the magnitude half-rise occurs at step $576$, yielding a lead of $+177$ steps. Because
the d20 configuration processes twice the number of tokens per step compared to the d12 configuration,
the three candidate clocks, which represent equal tokens, equal steps, and equal schedule fractions,
make predictions that differ by a factor of two. Our empirical observations align precisely with
the step clock. Specifically, the magnitude sink reaches its half-rise at the identical optimizer
step of $576$ at both depths, despite processing twice the tokens and following a different
schedule fraction, while its plateau value doubles from $76\times$ to $161\times$. This
behavior is a characteristic signature of a process operating past its critical batch size,
in which formation is rate-limited by sequential updates. This is consistent with
the hypothesis that the sink is structurally organized before it is filled with magnitude.
We restrict this step-invariance claim to the RMSNorm model, where the sink forms, as the
functional crossing of the \an{} model lacks a magnitude plateau to anchor it and is therefore
not step-invariant. Because public training ladders are labeled by token count and have unknown
tokens-per-step ratios, they cannot be used to evaluate a step-based axis. Consequently, this
controlled pair is the only experiment that can isolate the underlying clock.

\section{The quality margin}\label{app:margin}
\begin{figure}[t]\centering
\includegraphics[width=\linewidth]{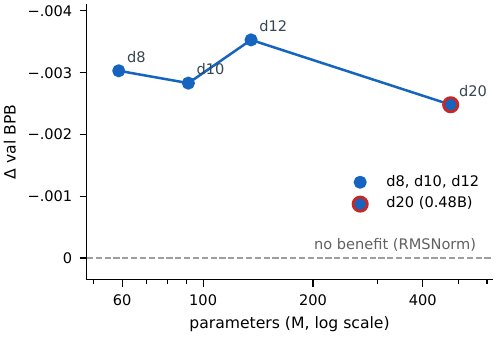}
\caption{The paired margin vs parameters ($58.7$M $\to$ $477$M, log scale; all points
3-seed). The vertical axis is $\Delta$ val \bpb{}, \an{} $-$ RMSNorm,
$\downarrow$ better. Through 0.48B the margin shows no trend with size; at 0.78B it is smaller at
$A{=}1$ (Table~\ref{tab:ladder}).}\label{fig:margin}
\end{figure}

To evaluate the quality implications of the amplitude budget, we examine whether pricing
the radial coordinate, rather than erasing it, yields a validation-loss improvement when
all other variables are held constant. Every comparative analysis consists of a paired
three-seed run under the strict one-code-version rule described in \S\ref{app:setup},
spanning $58.7$M to $477.1$M parameters. The two corners of the family,
RMSNorm ($A{=}0$) and unbounded ($A{=}\infty$), bracket \an{}.
Table~\ref{tab:depth} presents the margins by depth of \an{} and unbounded supporting the
margin analysis discussed in \S\ref{sec:exp}, and Figure~\ref{fig:margin} plots them against
parameter count.

\an{} outperforms RMSNorm in all three seeds ($3/3$) at every depth in this
table, and outperforms unbounded in all three seeds ($3/3$) from d8 to d12; at d20 unbounded
diverges in 2 of 3 seeds, and the seed that trains trails \an{} by $0.0012$. The interior of the
family beats both of its corners. $A{=}1$ is a
default rather than the optimum: on the shared validation set of Table~\ref{tab:ladder},
$A{=}2$ is better at 0.48B and 0.78B, and at 0.78B the $A{=}1$ margin is smaller ($-0.0015$). Although these margins are small in absolute terms,
ranging from $-0.0025$ to $-0.0035$ \bpb{} against RMSNorm, they remain sign-consistent
across every seed and depth, reaching $t{=}{-}10.1$ at d20 and
$t{=}{-}13.3$ for \an{} against unbounded at d12. The primary takeaway from
this table is that erasing the per-token radial coordinate discards a measurable validation
benefit at every evaluated depth, which \an{}'s bounded, parameter-free divisor
recovers. Conversely, unbounded relinquishes a portion of this margin,
establishing the bound as a quality feature in its own right rather than merely a safety valve.

\begin{table}[b]\centering\small
\setlength{\tabcolsep}{4.5pt}
\begin{tabular}{rrrr}
\toprule
d8 & d10 & d12 & d20 \\
\midrule
\multicolumn{4}{@{}l}{\an{} $-$ RMSNorm} \\
$-$0.00303 & $-$0.00283 & $-$0.00353 & $-$0.00248 \\
{\scriptsize 3/3, $t{=}{-}3.6$} & {\scriptsize 3/3, $t{=}{-}2.6$} & {\scriptsize 3/3, $t{=}{-}7.1$} & {\scriptsize 3/3, $t{=}{-}10.1$} \\
\addlinespace[3pt]
\multicolumn{4}{@{}l}{\an{} $-$ unbounded} \\
$-$0.00067 & $-$0.00152 & $-$0.00113 & --- \\
{\scriptsize 3/3, $t{=}{-}3.7$} & {\scriptsize 3/3, $t{=}{-}4.9$} & {\scriptsize 3/3, $t{=}{-}13.3$} & \\
\addlinespace[3pt]
\multicolumn{4}{@{}l}{unbounded $-$ RMSNorm} \\
$-$0.00237 & $-$0.00131 & $-$0.00240 & --- \\
{\scriptsize 3/3} & {\scriptsize 2/3} & {\scriptsize 3/3, $t{=}{-}5.8$} & \\
\bottomrule
\end{tabular}
\caption{Paired val-\bpb{} margins by depth (all 3-seed, paired within depth;
$\downarrow$ better). At d20 unbounded diverges in 2 of 3 seeds, so it has no paired
margin there; at d12, \an{} against unbounded is the table's most significant row.}\label{tab:depth}
\end{table}

\section{Quantization}\label{app:quant}
\paragraph{Protocol.} We perform simulated quantization using symmetric round-to-nearest
INT8 and INT4 formats applied to both the weights and input activations of every linear layer.
We evaluate both per-tensor and per-token scaling schemes; degradation
is measured as the change in validation bits-per-byte ($\Delta$ val \bpb{}) compared to the
same checkpoint evaluated in fp16 precision on a fixed slice of approximately $2$M tokens.
The W8A16 weight-only configuration serves as the no-op control. For outlier-aware quantization
methods, we evaluate AWQ with INT4 precision and a group size of $128$ \citep{lin2024awq}
at the d12 depth across three seeds, and SmoothQuant \citep{xiao2023smoothquant} using calibrated
per-channel scale migration. The d20 figures are three-seed means on one such slice. All of these are simulated
quantizers with dynamic per-tensor scales; Table~\ref{tab:int8} adds static calibrated scales,
real int8 kernels and downstream accuracy.

\begin{table*}[t]\centering\footnotesize
\setlength{\tabcolsep}{2.2pt}
\begin{tabular}{lrrrrrrrr}
\toprule
model & fp16 & W8A8 tensor & W8A8 token & W4A4 tensor & W4A4 token & W8A16 & W4A16 & act $|$max$|$ \\
\midrule
RMSNorm   & 0.9387 & 1.0822 {\scriptsize($+$.1435)} & 0.9410 {\scriptsize($+$.0023)} & 3.0778 {\scriptsize($+$2.139)} & 2.0137 {\scriptsize($+$1.075)} & 0.9387 {\scriptsize($+$.0000)} & 1.0143 {\scriptsize($+$.0756)} & 11029 \\
\an{} & 0.9354 & \textbf{0.9600} {\scriptsize($+$.0246)} & 0.9376 {\scriptsize($+$.0022)} & 2.6843 {\scriptsize($+$1.749)} & 1.6630 {\scriptsize($+$.7276)} & 0.9356 {\scriptsize($+$.0001)} & 0.9925 {\scriptsize($+$.0570)} & \textbf{1391} \\
unbounded & 0.9362 & 0.9649 {\scriptsize($+$.0287)} & 0.9389 {\scriptsize($+$.0027)} & 2.7664 {\scriptsize($+$1.830)} & 1.6878 {\scriptsize($+$.7516)} & 0.9363 {\scriptsize($+$.0001)} & 0.9835 {\scriptsize($+$.0473)} & 1689 \\
\bottomrule
\end{tabular}
\caption{Naive PTQ val \bpb{} (d12, 3-seed means; $\Delta$ vs fp16 in parentheses;
$\downarrow$ better). Per-tensor W8A8 is the main result ($5.8\times$ smaller degradation);
per-token scales erase the difference between models (the outlier is the whole mechanism); W8A16 is a
no-op for all models (control); W4A4 is broken for every model --- pricing makes per-tensor INT8
usable, it does not rescue INT4. These three d12 models predate the four-variant panel of
Table~\ref{tab:panel}; each set is matched within itself, and the panel's ratio is
$7.0\times$.}\label{tab:quantgrid}
\end{table*}

\begin{table}[t]\centering\small
\setlength{\tabcolsep}{2.0pt}
\begin{tabular}{lrrrr}
\toprule
model & fp16 & g128 RTN & g128 AWQ & AWQ gain \\
\midrule
RMSNorm & 0.8304 & $+$0.0498 & $+$0.0440 & $-$0.0058 \\
\an{}   & 0.8274 & $+$0.0328 & $+$0.0286 & $-$0.0042 \\
unbounded & 0.8276 & $+$0.0292 & $+$0.0244 & $-$0.0047 \\
\bottomrule
\end{tabular}
\caption{Weight-only INT4 (d12, 3-seed means; $\Delta$ vs fp16). AWQ improves every model by a
similar amount: the outlier-aware stack \emph{composes} with pricing rather than competing
with it.}\label{tab:awq}
\end{table}

\paragraph{Scale.} At the d20 scale, the performance gap under naive per-tensor W8A8
quantization widens. The RMSNorm baseline degrades by $+0.461$ \bpb{} ($+0.36$ to $+0.63$
across seeds), while \an{} degrades by $+0.063$ ($+0.05$ to $+0.07$), a $7.3\times$
smaller degradation that holds in every seed. The single largest activation entering any linear
layer does not track this gap at d20: across seeds, \an{}'s peak ranges from $2.6\times$ below
RMSNorm's to above it, while its damage is $5$--$12\times$ smaller in every seed, so a global
peak is the wrong summary of what sets per-tensor error at this scale. Per-token scales equalize
the models ($+0.025$ each). Applying SmoothQuant to
the same model pairs reduces the per-tensor W8A8 degradation to $+0.023$ for the RMSNorm
baseline and to $+0.013$ for \an{}. This intervention benefits both models,
as does the application of AWQ detailed in Table~\ref{tab:awq}. These results demonstrate
that our proposed method composes with outlier-aware quantization techniques
at every point we measured.

\section{Robustness}\label{app:robust}
\paragraph{Training fragility: the learning-rate frontier.} We evaluate a deliberately
fragile configuration in which the anchor is placed on the trunk norm --- the placement
\S\ref{app:boundaries} identifies as most exposed --- with RMS QK and
$\text{ReLU}^2$ at depth d8. This model is trained at learning-rate multipliers of
$\{1, 1.5, 2, 3, 4\}$. With this placement, unbounded skips $0$, $9$, and $739$ steps
at multipliers of $\times 1$, $\times 1.5$, and $\times 2$, respectively, and diverges
outright at multipliers of $\times 3$ and $\times 4$, yielding $1514$ and $1847$
skips with no finite \bpb{}. In contrast, the same placement under \an{}'s bound keeps exactly
zero skips, with a finite, monotonically degrading loss across the entire frontier,
from $0.974$ to $1.097$, without experiencing a sudden performance collapse. The bound
buys at least $4\times$ the learning-rate headroom in the exact configuration
engineered to overflow. The underlying failure mechanism involves $\text{ReLU}^2$ squaring
an uncapped gain, and capping this gain at $e$ prevents overflow while
preserving the anchor-relative gain.

\begin{figure}[t]\centering
\includegraphics[width=\linewidth]{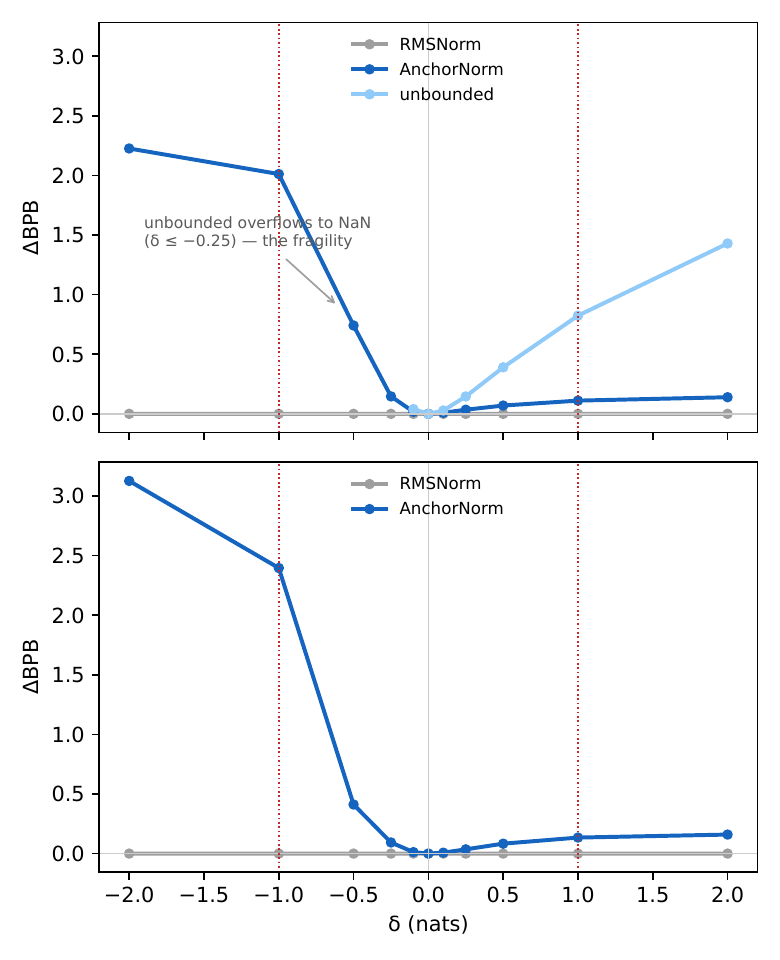}
\caption{$\Delta$\bpb{} against the unperturbed model under a jitter $\delta$ of the anchor's scale
(nats), 3-seed means. \emph{Top:} d12 (three models); \emph{bottom:} the 0.48B model (d20). RMSNorm is
provably invariant (flat --- the
probe's null control); \an{} degrades finitely and saturates (the tanh caps
$\log g$); unbounded overflows to NaN past $\delta \leq -0.25$ (plotted gap).}
\label{fig:perturb}
\end{figure}

\paragraph{Inference fragility: anchor perturbation.} The resolved pre-norm is wrapped
such that the anchor row is scaled by $e^{\delta}$ before the reference is computed at every
block, evaluated over $\delta \in [-2, +2]$ nats. A negative perturbation ($\delta < 0$)
shrinks the anchor's scale and consequently inflates every gain, representing the anchor-collapse
direction that $\text{ReLU}^2$ amplifies. We analyze the slopes at $\delta \approx 0$
expressed in $\text{nats}^{-1}$ as a three-seed mean with standard deviation, alongside
the robust band defined by $|\Delta\bpb{}| < 0.01$:

\begin{center}\small\setlength{\tabcolsep}{2.8pt}
\begin{tabular}{llrrr}
\toprule
scale & model & $+$side & $-$side & band \\
\midrule
d12 & RMSNorm & $0.000$ & $0.000$ & $\pm2.00$ \\
d12 & \an{} & $+0.091 \pm .005$ & $-0.174 \pm .005$ & $\pm0.10$ \\
d12 & unbounded & $+0.277 \pm .001$ & $-0.398 \pm .010$ & $\pm0.00$ \\
d20 & RMSNorm & $0.000$ & $0.000$ & $\pm2.00$ \\
d20 & \an{} & $+0.079 \pm .004$ & $-0.126 \pm .006$ & $\pm0.10$ \\
\bottomrule
\end{tabular}
\end{center}

\noindent RMSNorm's exact invariance doubles as the control that the probe injects
nothing spurious. \an{} is finite everywhere on the grid, ${\sim}2.3\times$ less
sensitive on the collapse side, and its collapse slope \emph{improves} at scale ($-0.126$ vs
$-0.174$); the unbounded model's safe band is zero. Collapse is steeper than inflation
(${\sim}1.9\times$) in \an{} and unbounded alike, matching the ReLU$^2$-amplified mechanism.

\paragraph{Streaming: the stateful decode.} \S\ref{sec:method} argues that the reference
is a model constant; our measurements confirm it. Recording
$\mathrm{rms}(x_0)$ at every pre-norm site from a single-token \texttt{BOS} forward pass
and replaying it matches the slot-0 values of actual windows to within $7.3\times10^{-6}$
(bf16 rounding). Furthermore, the cross-window coefficient of variation of the slot-0
value is exactly $0$, and the replay is bit-exact when slot 0 is already a \texttt{BOS} token.
In sliding-window perplexity evaluations at depth d12 with three seeds and a window size of
$W = 1024$, evicting the KV cache of position~0 entirely increases the perplexity of the
\an{} with its stored reference by $+0.96$ PPL, compared to an increase of $+0.72$ PPL for the RMSNorm
baseline. These values are of the same order of magnitude and are statistically indistinguishable
at $n = 3$. This residual is the value of the functional sink, which both models
pay. Conversely, re-deriving the reference from the active window contents,
which represents an incorrect implementation, incurs a severe penalty of $+34.2$ PPL. This
demonstrates that the previously identified anchor-retention requirement is a property of
that specific implementation rather than the underlying method itself. Pinning does not
rescue unbounded, which consistently produces NaN results in all three seeds,
whether or not the reference is stored. Losing the functional sink shifts the input
distribution, and only a bounded gain survives this shift. The streaming
approach of \citet{xiao2023streamingllm} must retain position~0's KV so that
subsequent tokens can attend to it; \an{} requires storing only $L$ floats. We note that
these figures are obtained from re-laid contiguous windows rather than a live decoding loop.

\section{Boundary experiments}\label{app:boundaries}
\paragraph{Residual placement.} The anchor can price the
residual stream at three points of increasing stringency (unbounded unless marked bounded, d8,
three paired seeds). Placing the anchor at the \emph{read} yields
$-0.00187$ across all three seeds ($3/3$), whereas placing it on the branch
\emph{write} degrades performance by $+0.00281$. Placing it on the accumulated \emph{trunk},
corresponding to Post-LN placement, proves ruinous, resulting in a degradation of $+0.01127$.
Furthermore, adding the read anchor on top of a trunk anchor recovers no performance, yielding
an interaction of $+0.00263$, because the trunk clamp destroys the exact ratios that the
read anchor preserves. This penalty is a consequence of placement rather than the anchor itself.
At every matched placement, the anchor outperforms an RMS norm in the same slot:
the branch-write yields $-0.00072$ compared to $+0.00353$ for the RMS sandwich, and
the trunk yields $-0.0032$ compared to classic RMS Post-LN. Moreover, the bound leaves the
ladder intact, with the bounded trunk still at $+0.01107$, demonstrating that placement
stringency and gain fragility represent orthogonal axes. This serves as the in-house counterpart
to the write-normalization cohort identified in our survey, confirming that constraining the
write eliminates the sink at the cost of model quality, regardless of where the constraint
is applied.

\paragraph{Two pre-norm read sites.} There are two pre-norm read sites in the residual stream,
one before the attention sublayer and one before the MLP. We evaluate unbounded
at each site separately and at both sites together.
The results (d8, $2\times2$, 3 seeds) reveal that anchoring the pre-attention norm alone captures the benefit ($-0.00226$), anchoring
the pre-MLP norm alone hurts ($+0.00174$), and the dissociation between the two sites is the
sharpest contrast in the block ($0.0040$, $t{\approx}{-}8.1$). At d12, anchoring both sites is a
wash against attention-only ($+0.00022$, $t{\approx}0.5$; both beat RMSNorm by ${\sim}{-}0.0019$),
consistent with the conditioning penalty fading with depth (\S\ref{app:mech}), which is why the deployed
configuration anchors both. The benefit arises where attention \emph{mixes} the stream, whereas the
per-token MLP has no cross-token read to exploit it.

\paragraph{Score path vs value path.} Within the attention block,
the same decomposition reveals a sign structure predicted by the consumer types. Anchoring the
QK score path on top of the read anchor degrades performance by $+0.00470$ when unbounded,
which is reduced by approximately $65\%$ to $+0.00165$ when the bound is applied. This occurs
because a wide per-head gain multiplies the pre-softmax logits, representing the gain-driven
component, whereas the remaining degradation stems from the score geometry itself, which cannot
be corrected by bounding. With the bound active, the all-locus configuration shifts from a
regression of $+0.00245$ to a small improvement of $-0.00124$ across all three seeds
($3/3$). Conversely, anchoring the \emph{value} path improves performance, yielding $-0.00137$
compared to RMS-V ($t{\approx}{-}3.3$). In this locus,
however, bounding hurts --- uniquely among the loci --- by $+0.00067$
($t{=}11.2$, $3/3$), establishing a performance ordering where the raw
baseline is superior to the unbounded anchor-V, which is superior to the bounded anchor-V,
which in turn outperforms RMS-V. This map is consistent: the bound
is beneficial wherever large gains destabilize the model, such as in residual writes, scores,
or $\text{ReLU}^2$ layers, but is detrimental where the gain itself constitutes the signal,
such as the value read, the sole consumer of the radial bus. Consequently,
the deployed QK configuration remains RMS in every model of this work.

\paragraph{Sensitivity across activations.} For the matched d12 sweep spanning three
activations, two variants, and three seeds under a single code version, the performance margin is
$-0.00352$ under $\text{ReLU}^2$ ($3/3$), $-0.00222$ under SwiGLU ($3/3$), and
a null under GELU ($+0.00003$, $1/3$, sign-inconsistent). Although
SwiGLU is not positively homogeneous because its sigmoid gate introduces an intrinsic scale,
it retains two-thirds of the margin, indicating that mathematical homogeneity is not the
separating factor. We report this empirical boundary without claiming a specific underlying
mechanism. Both multiplicative activations preserve the margin, whereas the single smooth
pointwise mapping loses it, which is a suggestive but untested observation. A key caveat
limiting the weight of the GELU null is that the GELU baseline is $0.9\%$ worse than
the other two configurations, measuring $0.8805$ compared to $0.8725$, meaning the null
result occurs within a less optimal training recipe. At twice the recipe's learning rate the
margin holds under ReLU, GELU and GeGLU (\S\ref{sec:exp}); under GELU the gain comes from \an{}
using the higher rate, which RMSNorm does not. The representation and
quantization axes are \emph{not} restricted by the choice of activation function. Under SwiGLU,
\an{} converges to the same entropy endpoint as under $\text{ReLU}^2$, reaching
$4.00$ nats from a $1.9\times$ different baseline, and exhibits comparable INT8 quantization
degradation of $+0.023$ versus $+0.019$, with $3/3$ seed consistency on both axes. This confirms
that the loss margin is the sole axis constrained by an activation boundary.

\paragraph{Probe conventions for the four-variant panel.} In Table~\ref{tab:panel}, the four-variant
d12 panel, the sink share $s$ represents the anchor token's share
of the total residual norm mass. The terms $p_1$ and $H(X)$ denote the top spectral share
and the matrix-based entropy of the block-input stream, respectively, computed following
\citet{queipo2026sinks}. These are defined as $p_j = \sigma_j^2 / \lVert X\rVert_F^2$ and
$H = -\sum_j p_j \log p_j$, evaluated over the mid-band layers from layer $1$ to $L-2$.
The final layer is excluded because it is elevated by pre-head equalization in every
model, and mixing these conventions would understate the gaps between models by a factor of $2$
to $4$. Because entropy is scale-invariant, these observations are not a units artifact
of \an{}'s smaller stream. The head-wise write variant follows the methodology
of \citet{li2026structural}, and the sandwich variant introduces a standard RMS
norm on each branch output. Every cell in the table represents a three-seed
mean evaluated under a single code version and training recipe.

\end{document}